\documentclass[10pt,twocolumn,letterpaper]{article}

\usepackage[pagenumbers]{cvpr}       

\usepackage{cuted} 

\usepackage{currfile} 

\usepackage{caption} 

\usepackage{siunitx}
\usepackage{subcaption}
\graphicspath{{figures/}}

\usepackage{tikz}
\usetikzlibrary{arrows.meta,fit,backgrounds}
\definecolor{cvprblue}{rgb}{0.21,0.49,0.74}
\usepackage[pagebackref,breaklinks,colorlinks,allcolors=cvprblue]{hyperref}

\usepackage[T1]{fontenc}        
\usepackage{microtype}          
\usepackage{xurl}               
\def\confName{CVPR}
\def\confYear{2027}

\title{From Undersampling to Latent Shifts: Characterizing Spatiotemporal Degradation Sensitivity of a Frozen V-JEPA Encoder\\ in Accelerated Cardiac Cine MRI}

\author{%
\begin{tabular}{ccc}
Christina Washington &
Kishor Gupta, Ph.D. &
Khalil Shujaee, Ph.D. \\
{\small\textit{Dept. of Cyber Physical Systems}} &
{\small\textit{Dept. of Cyber Physical Systems}} &
{\small\textit{Dept. of Cyber Physical Systems}} \\
{\small\textit{Clark Atlanta University}} &
{\small\textit{Clark Atlanta University}} &
{\small\textit{Clark Atlanta University}} \\
{\small Atlanta, Georgia, USA} &
{\small Atlanta, Georgia, USA} &
{\small Atlanta, Georgia, USA} \\
{\small ORCID: 0009-0001-4893-6540} &
{\small kgupta@cau.edu} &
{\small kshujaee@cau.edu}
\end{tabular}%
}

\begin{document}
\maketitle

\begin{figure*}[t]
\centering
\resizebox{\textwidth}{!}{%
\begin{tikzpicture}[x=1mm, y=1mm, font=\footnotesize, >={Stealth[length=2mm]},
  box/.style={draw, rounded corners=2pt, align=flush center, inner sep=2.5pt, minimum height=10mm, execute at begin node={\hyphenpenalty=10000\exhyphenpenalty=10000}},
  data/.style={box, fill=blue!7, draw=blue!50!black, text width=24mm},
  enc/.style={box, fill=gray!15, draw=gray!60!black, text width=16mm},
  lat/.style={box, fill=violet!8, draw=violet!60!black, text width=22mm},
  ana/.style={box, fill=orange!10, draw=orange!70!black, text width=62mm, minimum height=12mm},
  rec/.style={box, fill=green!8, draw=green!45!black, text width=40mm, minimum height=13mm},
  arr/.style={->, thick},
  grp/.style={draw, dashed, rounded corners=4pt, inner sep=3pt}]
\node[data] (k)    at (12,-7)  {Fully sampled\\cardiac cine MRI};
\node[data] (mask) at (42,3)   {Undersampling\\$R=1.25$--$14$};
\node[data] (zf)   at (70,3)   {Zero-filled cine};
\node[data] (x)    at (70,-17) {Fully sampled cine\\(ground truth)};
\node[box, fill=blue!15, draw=blue!50!black, text width=31mm, minimum height=10mm] (base) at (104,-7) {\textbf{Zero-Filled Baseline}\\\textbf{Degradation (\S4.1)}\\{\scriptsize PSNR, SSIM, NMSE}};
\node[enc]  (e1)   at (138,3)  {Frozen\\V-JEPA~2.1};
\node[enc]  (e2)   at (138,-17){Frozen\\V-JEPA~2.1};
\node[lat]  (zr)   at (164,3)  {Undersampled\\tokens};
\node[lat]  (zref) at (164,-17){Reference\\tokens};
\node[lat, text width=30mm] (sh) at (200,-7) {\textbf{Latent shift}\\difference between the\\two sets of tokens};
\draw[arr] (k.east) -- ++(3,0) |- (mask.west);
\draw[arr] (k.east) -- ++(3,0) |- (x.west);
\draw[arr] (mask) -- (zf);
\draw[arr] (zf) -- (e1);
\draw[arr] (x) -- (e2);
\draw[arr] (zf.east) -- ++(3,0) |- ([yshift=2mm]base.west);
\draw[arr] (x.east) -- ++(3,0) |- ([yshift=-2mm]base.west);
\draw[arr] (e1) -- (zr);
\draw[arr] (e2) -- (zref);
\draw[arr] (zr.east) -- ++(4,0) |- ([yshift=2mm]sh.west);
\draw[arr] (zref.east) -- ++(4,0) |- ([yshift=-2mm]sh.west);

\node[ana] (law) at (38,-40)  {\textbf{Latent Shift vs.\ Undersampling (\S4.2)}\\acceleration \vs L-MAE};
\node[ana] (met) at (114,-40) {\textbf{Latent Shift vs.\ Image Degradation (\S4.3)}\\latent shift compared with the baseline\\PSNR, SSIM and NMSE};
\node[ana] (loc) at (190,-40) {\textbf{Error Localization (\S4.5)}\\per-token shift (needs reference) and ridge probe\\(undersampled tokens only) \vs decoded-image error};
\draw[thick] (sh.south) -- (200,-28) -- (38,-28);
\draw[arr] (38,-28) -- (law.north);
\draw[arr] (120,-28) -- ([xshift=6mm]met.north);
\draw[arr] (190,-28) -- (loc.north);
\draw[arr, densely dashed, blue!50!black] (base.south) -- (base.south |- met.north);
\begin{scope}[on background layer]
\node[grp, draw=orange!70!black, fit=(law)(met)(loc), label={[font=\footnotesize\bfseries, text=orange!60!black, anchor=north west]south west:Latent Shift and Error Localization (\S4.2--4.3, \S4.5)}] {};
\end{scope}

\node[rec] (dec) at (35,-70)  {\textbf{Decoder}\\ViT trained on\\fully sampled tokens};
\node[rec] (ad)  at (88,-70)  {\textbf{Adapted decoder}\\fine-tuned on\\undersampled tokens};
\node[rec] (fus) at (141,-70) {\textbf{Fusion}\\blend zero-filled\\and decoded images};
\node[box, fill=yellow!12, draw=yellow!50!black, text width=40mm, minimum height=13mm] (cmp) at (194,-70) {\textbf{Compare with}\\fully sampled and\\zero-filled cines};
\draw[arr] (dec) -- (ad);
\draw[arr] (ad) -- (fus);
\draw[arr] (fus) -- (cmp);
\draw[thick] (zr.north) -- ++(0,3) -| (228,-40);
\fill (228,-40) circle (0.6);
\draw[arr] (228,-40) -- (loc.east);
\draw[arr] (228,-40) |- (35,-56) node[pos=0.84, above, font=\scriptsize\itshape] {frozen tokens} -- (dec.north);
\draw[arr, densely dotted] ([xshift=-12mm]loc.south) |- (141,-53) -| (fus.north);
\node[font=\scriptsize\itshape, anchor=west] at ([xshift=-11mm]loc.south |- 0,-50) {map guides blending};
\begin{scope}[on background layer]
\node[grp, draw=green!45!black, fit=(dec)(ad)(fus)(cmp), label={[font=\footnotesize\bfseries, text=green!40!black, anchor=north west]south west:Reconstruction from Frozen Tokens (\S4.4)}] {};
\end{scope}
\node[font=\scriptsize\itshape, anchor=north east, align=right] at (224,-80) {All probes, decoders and fusion weights are fitted on the other subject fold.};
\end{tikzpicture}}
\caption{\textbf{Evaluation pipeline.} Fully sampled cines are undersampled and both versions are encoded by the frozen V-JEPA 2.1 encoder. The latent shift is related to acceleration and image quality; a ridge probe on the undersampled tokens locates decoded-image error; a decoder maps the tokens back to images.}
\label{fig:overview}
\end{figure*}
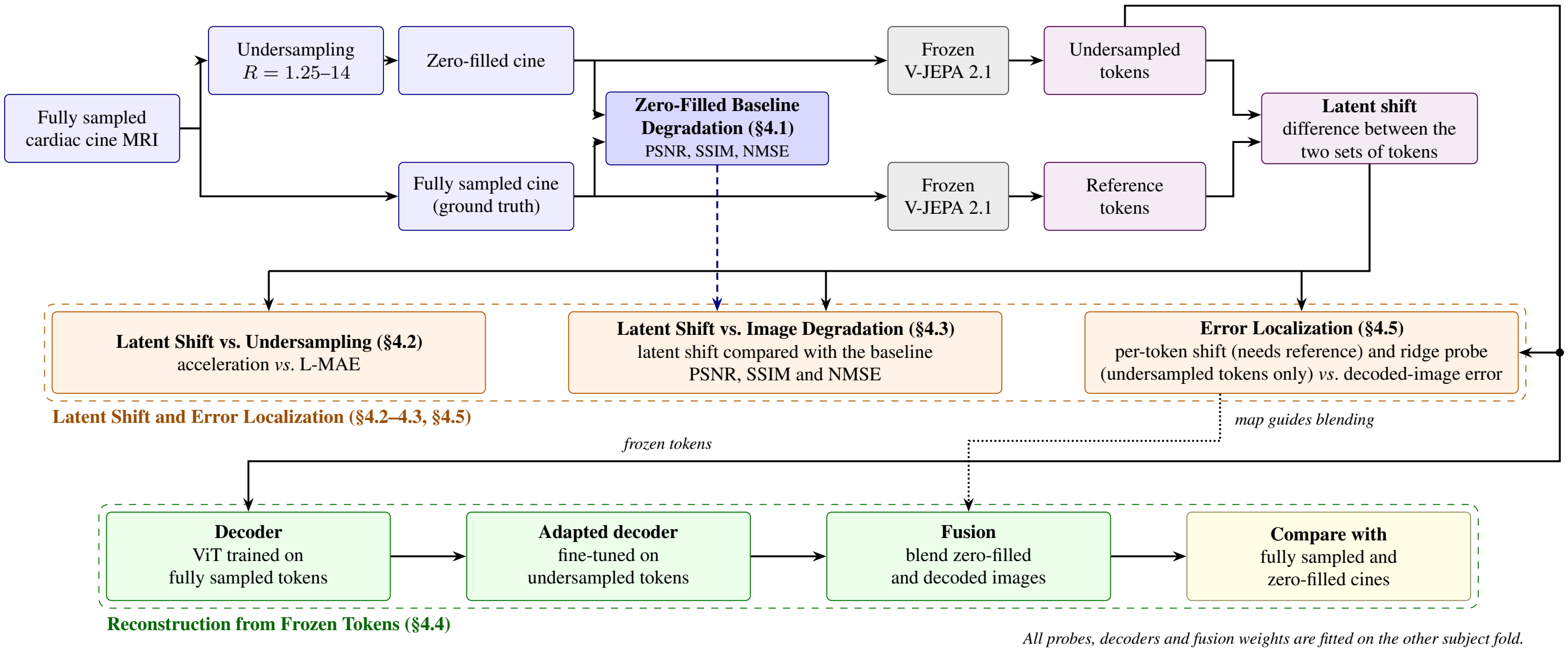

\begin{abstract}
Cardiac cine magnetic resonance imaging (MRI) can require prolonged data acquisition, increasing susceptibility to motion artifacts and limiting acquisition efficiency. Cartesian k-space undersampling reduces acquisition time but introduces aliasing artifacts and loss of spatial detail. Understanding how these measurement-domain degradations translate into learned latent representations is essential for the application of pretrained vision models to computational imaging. This study investigates the sensitivity of a frozen Video Joint-Embedding Predictive Architecture (V-JEPA 2.1) to controlled undersampling and examines the extent to which its spatiotemporal representations retain information relevant to image reconstruction. Using fully sampled cardiac cine sequences from the open-access Ohio State Cardiac MRI Raw Data (OCMR) dataset, we apply controlled Cartesian k-space undersampling across multiple acceleration factors and magnetic field strengths. We develop a quantitative experimental framework to characterize latent-space displacement, spatial error localization, and image reconstruction using a lightweight Vision Transformer decoder. Quantitative analysis reveals a systematic power-law relationship between the fraction of k-space measurements removed and global latent displacement. Based on this relationship, we introduce the Latent Degradation Scaling Model (LDSM), an empirical mathematical formulation that characterizes the sensitivity of learned visual representations to incomplete physical measurements. Global latent shifts closely track within-scan image degradation, as measured by peak signal-to-noise ratio (PSNR), structural similarity index (SSIM), and normalized mean squared error (NMSE). The observed latent-shift behavior exhibits consistent trends across sampling masks, temporal contexts, encoder architectures, and magnetic field strengths. Spatial analysis further reveals a distinction between global degradation sensitivity and localized reconstruction error detection. Linear probing demonstrates that reconstruction error information remains accessible within frozen representations, although comparable or stronger performance is achieved using image-domain cues. Decoder experiments characterize the recoverability of image-domain information from latent representations, identifying a reconstruction fidelity ceiling even under fully sampled conditions. Adaptation to undersampled representations primarily mitigates intensity bias, achieving PSNR values approaching the zero-filled reconstruction baseline at high acceleration factors. Collectively, these findings establish a quantitative framework for characterizing the propagation of physical measurement degradation into learned latent representations. This work advances the understanding of pretrained spatiotemporal vision architectures in computational imaging and provides a foundation for developing representation-aware reconstruction and reliability assessment methods for accelerated MRI.
\end{abstract}

\section{Introduction}
\label{sec:intro}

Cardiac cine magnetic resonance imaging (MRI) records the beating heart over the cardiac cycle and is a reference standard for assessing cardiac structure and function~\cite{kramer2020scmr}. Because a cine is built from data collected over several heartbeats, acquisitions are long~\cite{ridgway2010cmrphysics} and easily corrupted by cardiac and respiratory motion~\cite{ferreira2013artefacts,bustin2020csai}. Using an acceleration factor $R$, MRI can be accelerated by undersampling $k$-space, keeping roughly $1/R$ of the phase-encoding lines~\cite{pruessmann1999sense,bustin2020csai} at the cost of aliasing and loss of detail~\cite{lustig2007sparse}.

Deep networks now reconstruct undersampled MRI well~\cite{schlemper2018cascade,hammernik2018vn,aggarwal2019modl,sriram2020e2evarnet}, but they can be sensitive to small changes in their input~\cite{antun2020instabilities}. Reconstructions are scored with peak signal-to-noise ratio (PSNR), the structural similarity index (SSIM)~\cite{wang2004ssim} and normalized mean squared error (NMSE), which compare two images~\cite{wang2009mse}, but this comparison does not provide information about changes in a learned representation.

Joint-embedding predictive architectures (JEPAs) learn by predicting the features of hidden parts of the input rather than its pixels~\cite{assran2023ijepa,bardes2024vjepa}. The video joint-embedding predictive architecture V-JEPA~2.1, trained on natural video, produces a feature vector for every small space-time patch of a clip~\cite{murlabadia2026vjepa21}. A cardiac cine is also a video, but its frames are reconstructed from measured $k$-space signals. Undersampling changes cardiac cines in ways determined by the acquisition rather than by camera motion or compression~\cite{lustig2007sparse}. Whether a model trained only on natural video responds to these changes in a consistent and measurable way has been underexplored.

In this study, we investigate how controlled physical measurement degradation propagates into learned spatiotemporal visual representations. Our experimental framework follows the acquired signal through retrospective k-space undersampling, zero-filled reconstruction, frozen V-JEPA 2.1 encoding, latent-space displacement measurement, spatial error localization, and image reconstruction. Using fully sampled cardiac cine MRI acquisitions from the Ohio State Cardiac MRI Raw Data (OCMR) dataset~\cite{chen2020ocmr}, we characterize the relationship between incomplete physical measurements and latent representation sensitivity. This signal-processing analysis is guided by three research questions.

\begin{itemize}
    \item \textbf{RQ1:} Do V-JEPA 2.1 latent shifts track standard image degradation metrics (PSNR, SSIM and NMSE) as cardiac cine MRI undersampling increases? 
  \item \textbf{RQ2:} How well can a Vision Transformer decoder reconstruct images from frozen V-JEPA 2.1 representations, compared with fully sampled and zero-filled cardiac cine MRI reconstructed by inverse fast Fourier transform (IFFT)? 
    \item \textbf{RQ3:} Can the representation show where image errors occur, and can this information guide reconstruction? 
\end{itemize}

As a result of this study, our main contributions are:

\begin{itemize}

\item \textbf{Physics-controlled experimental framework.}
We introduce a quantitative framework for characterizing the propagation of controlled k-space undersampling into frozen spatiotemporal visual representations.

\item \textbf{Latent Degradation Scaling Model (LDSM).}
We introduce an empirical mathematical formulation describing the relationship between the fraction of k-space measurements removed and global latent-space displacement, and characterize its association with PSNR, SSIM, and NMSE.

\item \textbf{Representation sensitivity and spatial error localization.}
We establish a distinction between global degradation sensitivity and localized reconstruction error detection through comparisons of per-token latent shifts, linear probing, and image-domain controls.

\item \textbf{Frozen-feature reconstruction.}
We characterize image recoverability from frozen video representations through direct decoding, decoder adaptation, and error-guided blending.

\end{itemize}

\section{Related Work}
\label{sec:related}
Our study draws on several lines of related research. Frozen natural-domain encoders have been used as priors inside accelerated cardiac MRI reconstruction~\cite{hashmi2026natural}, natural videos have been used to train dynamic MRI reconstruction~\cite{jaubert2024training}, and JEPA video models have been pretrained on cardiac MRI for downstream tasks~\cite{jacob2026mrjepa}. These works use pretrained features to reconstruct or analyze images, however, none measures how controlled $k$-space undersampling changes the representation of a frozen natural-video encoder against a fully sampled reference. Our study draws on the following areas of related work:
\begin{itemize}
    \item \textbf{Self-supervised video representations.} Masked autoencoders (MAEs) reconstruct hidden pixels of images~\cite{he2022mae} and videos~\cite{tong2022videomae}, whereas JEPAs predict the features of hidden regions~\cite{assran2023ijepa}. V-JEPA applies this idea to video~\cite{bardes2024vjepa}, V-JEPA~2 scales it for understanding, prediction and planning~\cite{assran2025vjepa2}, and V-JEPA~2.1 adds a dense objective that makes each token more spatially detailed~\cite{murlabadia2026vjepa21}. Image models such as DINOv2 also provide strong frozen features, one frame at a time~\cite{oquab2024dinov2}. These models are evaluated on natural images and video, not on degradation controlled at the level of the acquired signal.
    \item \textbf{Foundation models for cardiac imaging.} CineMA pretrains a masked autoencoder on about 15 million cine MRI images~\cite{fu2025cinema}, and EchoJEPA applies a V-JEPA objective to echocardiography and tests robustness to acoustic perturbations~\cite{munim2026echojepa}. Both rely on medical pretraining and downstream tasks; we keep an encoder trained only on natural video frozen and study its response to controlled MRI undersampling.
    \item \textbf{Robustness to degradation.} Benchmarks such as ImageNet-C apply synthetic perturbations directly to images~\cite{hendrycks2019imagenetc}, and MRI reconstruction networks can be sensitive to small changes in their measurements~\cite{antun2020instabilities}. We instead remove $k$-space lines, so the amount and pattern of missing data are known and every input has a fully sampled reference.
    \item \textbf{Deep MRI reconstruction and error estimation.} Cascaded, unrolled and physics-guided networks reconstruct undersampled MRI~\cite{schlemper2018cascade,hammernik2018vn,aggarwal2019modl,sriram2020e2evarnet}, generative priors improve robustness~\cite{jalal2021robust}, and public raw-data datasets support evaluation~\cite{zbontar2018fastmri,chen2020ocmr,wang2024cmrxrecon}. Uncertainty is usually estimated with stochastic or generative models~\cite{edupuganti2021uncertainty}, whereas error maps measure the actual difference from a reference image~\cite{wang2004ssim,wang2009mse}. We propose no new reconstruction method and use the zero-filled image as a simple baseline.
    \item \textbf{Probing and inverting representations.} Representations have been studied by inverting them back to images~\cite{mahendran2015inverting,dosovitskiy2016inverting} and by training lightweight probes on frozen features~\cite{alain2016probes}, in both cases on clean natural images. We apply both approaches to inputs with controlled degradation.
\end{itemize}

\section{Experimental Methodology}
\label{sec:method}

\subsection{Dataset}
\label{sec:dataset}
The study uses 53 fully sampled short-axis cardiac cine MRI series from the open-access OCMR dataset~\cite{chen2020ocmr}, acquired at 0.55\,T, 1.5\,T and 3\,T. All evaluations use the middle slice of each series with all of its cardiac phases.

\paragraph{Training and evaluation.} Because OCMR does not link sessions to individuals, each imaging session is treated as one subject, and all its series are kept in the same fold. Two-fold subject-level cross-validation separates training and testing: models are trained on one group of subjects, tested on the other, and then the roles are reversed. Because each fold serves once as the test set and once as the training set, all 53 series are evaluated exactly once, each by models that never saw its session. The two folds contain 13 sessions each (22 and 31 series), and each includes all three field strengths. The decoder is trained on up to six slices per training series, including the middle slice, but evaluated on the middle slice only.

\subsection{Undersampling}
\label{sec:undersampling}

Undersampling is applied by removing phase-encoding lines from the Cartesian $k$-space data. For an acceleration factor $R$, a fraction $1/R$ of the phase-encoding lines is retained, rounded to the nearest whole number. Nine accelerations are used, $R=1.25$, 1.5, 2, 4, 6, 8, 10, 12 and 14, and each is described by the fraction of lines removed, $g$:
\begin{equation}
g = 1 - \frac{1}{R}.
\label{eq:g}
\end{equation}
Setting the missing lines to zero before reconstruction gives the zero-filled image.

A sampling mask is a binary pattern over the phase-encoding lines that marks each line as acquired or removed. Because the center of $k$-space carries most of the image's contrast and energy, half of the retained lines in each mask form a contiguous block at the center, and the rest are chosen at random from the outer lines. This random choice uses a seed fixed for each series (the starting value of the random number generator), so it differs between series but is identical and reproducible every time a series is processed. The same mask is used for every cardiac phase of a series, and masks for different values of $R$ are drawn independently rather than nested.

Both the fully sampled and the zero-filled images are reconstructed by applying an inverse fast Fourier transform (IFFT) to each receiver coil's data and combining the coil images by root-sum-of-squares. All images are then divided by the maximum of the fully sampled cine, a reference-derived scale that keeps intensities comparable across accelerations.

\subsection{Evaluation Regions \& Metrics}
\label{sec:regions}
Image quality is measured over the scanner field of view (FOV) and inside a heart box. The heart box is a rectangle around the pixels whose intensity varies most over the cardiac cycle in the fully sampled cine (examples in Supp.\ Fig.~S10). This follows established motion-based methods for locating the heart in cine MRI, which rely on the heart being the only large structure in the field of view that moves at the cardiac rate~\cite{lin2006automated,zhong2014automatic}. This approach is used because OCMR provides no segmentation labels and metrics over the whole FOV are dominated by static anatomy and background. Because it is derived from the fully sampled reference, the heart box is used only for evaluation. Unless stated otherwise, image-quality tables and error localization use the heart box, whereas comparisons of the latent shift with image quality use the whole FOV, because the latent shift is computed over the whole image.

In both the FOV and the heart box, the zero-filled and decoded images are compared with the fully sampled image using PSNR, SSIM~\cite{wang2004ssim} and NMSE~\cite{wang2009mse}. Because decoded images can be darker than the reference, we also report the brightness ratio, the mean intensity of an image divided by that of the reference, and a matched SSIM, computed after adjusting each frame's brightness and contrast to match the reference. Matched SSIM separates errors in structure from overall changes in intensity. PSNR is reported in dB. The other metrics have no units.

\subsection{Measuring Latent Shift}
\label{sec:encoder}
The encoder is the V-JEPA~2.1 ViT-L/16 checkpoint \texttt{vjepa2\_1\_vitl\_dist\_vitG\_384}, using its final-layer tokens. It expects 64-frame clips of $384\times384$ pixels. Each cine, which covers one cardiac cycle in fewer frames, is therefore repeated cyclically to 64 frames, and each frame is resized to $384\times384$ pixels. The encoder returns one feature vector (token) for each two-frame, $16\times16$-pixel patch of the resized input. The difference between corresponding tokens from the fully sampled and zero-filled cines is the latent shift. 

\paragraph{Latent mean absolute error} Averaging the absolute value of the latent shift over all tokens and feature dimensions gives the latent mean absolute error (L-MAE), which summarizes the overall change in the encoder's representation between the fully sampled and zero-filled versions of a cine. For a cine encoded into $N$ tokens with $D$ feature dimensions each, L-MAE is

\begin{equation}
\mathrm{L\text{-}MAE}=\frac{1}{ND}\sum_{i=1}^{N}\big\lVert z_i^{(R)}-z_i^{\mathrm{ref}}\big\rVert_1,
\label{eq:lmae}
\end{equation}
where $z_i^{\mathrm{ref}}$ and $z_i^{(R)}$ are the $i$-th tokens of the fully sampled and zero-filled cines. L-MAE is in the encoder's dimensionless feature units. Because the shift requires the fully sampled cine, it is an analysis tool rather than a measure that could be computed at scan time.

To characterize the relationship between physical measurement degradation and latent-space displacement, we introduce the Latent Degradation Scaling Model (LDSM), an empirical power-law formulation in $g$, the fraction of phase-encoding lines removed. The model is parameterized by a scaling coefficient $a$ and a dimensionless exponent $p$. We compare this formulation with five alternative curves, including a linear function of $g$, using held-out subjects and acceleration factors excluded from fitting. Repeated-measures correlation (rm-r) quantifies the association between L-MAE and PSNR, SSIM, and NMSE within each scan, accounting for differences between scans.

\subsection{Reconstructing Images from Frozen Tokens}
\label{sec:decoder}
Following the decoder design of masked autoencoders ~\cite{he2022mae}, a lightweight vision transformer decoder (ViT) is trained to reconstruct images from frozen tokens of fully sampled training cines. It is then applied to tokens from both fully sampled and undersampled test cines. Reconstruction from fully sampled tokens shows how well the decoder performs before any undersampling, which we call the fully sampled decoding baseline. Comparing it with reconstructions from undersampled tokens shows the additional loss caused by missing measurements, and comparing decoded images with zero-filled images shows whether decoding improves on the zero-filled reconstruction. We also report how far acceleration can increase before decoded quality falls clearly below this baseline, which describes the tested decoder rather than a clinical threshold.

The decoder has 6 transformer layers of width 512 with 8 heads and a convolutional refinement head (about 20M parameters), trained for 60 epochs with AdamW (learning rate $3\times10^{-4}$) on an L1 plus 0.2\,(1$-$SSIM) loss; adaptation fine-tunes it for 20 epochs at $10^{-4}$. The ridge probe uses each token, the mean of its grid row and a constant as inputs, with its penalty selected by leave-one-subject-out validation inside the training fold, so test subjects are never used for model selection.

\subsection{Spatial Error Localization}
\label{sec:maps}
Spatial error localization tests whether larger token shifts occur where decoded images have larger errors. Reference error maps are obtained by comparing decoded images with fully sampled images after matching brightness and contrast. A ridge regression probe is used to predict local error from undersampled tokens, with training and evaluation performed on separate subject folds. The probe for each test fold is trained on error maps produced by the decoder fitted on that test fold's sessions, so its training targets depend indirectly on the test sessions, although the probe never sees test-session tokens or error maps. Unlike token shifts, the probe needs no fully sampled image at test time, although its inputs share the reference-derived intensity scale (\cref{sec:undersampling}). Controls are ridge regressions fitted on the other fold with a fixed penalty. They use position inside the heart box, decoded-image statistics, the disagreement map (the difference between the zero-filled and decoded images), or a combination of these inputs. Combinations with the probe average the within-cine ranks of the two maps without further fitting. Comparisons also include image intensity as a simple baseline. Each map is evaluated by its ability to identify the 10\% of patches with the largest errors, measured using the area under the receiver operating characteristic curve (AUROC) and the area under the precision--recall curve (AUPRC). AUROC, AUPRC and precision at the 10\% budget (P@10\%) are computed separately for each cine and acceleration, with the top-10\% error patches defined within that cine, and then averaged within subjects.

\subsection{Ablations and Statistical Analysis}
\label{sec:ablation}
Additional experiments test one factor at a time in order to isolate the effect of each design choice on the latent shift and error localization.
\begin{itemize}
    \item \textbf{Sampling pattern.} Uniformly random or equally spaced lines replace the central-block mask.
    \item \textbf{Temporal context.} 16- or 2-frame clips are encoded instead of 64.
    \item \textbf{Encoder.} Alternative encoders include V-JEPA~2~\cite{assran2025vjepa2} and the image model DINOv2~\cite{oquab2024dinov2}, applied frame by frame.
   \item \textbf{Feature-distance measure.} L-MAE averages absolute differences between tokens (an L1 distance). It is compared with relative L2 distance, the Euclidean (straight-line) distance between the undersampled and reference tokens divided by the size of the reference tokens, and with cosine distance, which measures only the change in each token's direction.
    \item \textbf{Error predictor.} Error predictors include ridge regression and a small multilayer perceptron (MLP).
    \item \textbf{Field strength.} Results are examined by scanner field strength, and an error predictor trained at two field strengths is tested on the third.
\end{itemize}
Except for the field-strength analysis, these experiments do not use a decoder, so reference error maps compare zero-filled images with fully sampled images. Results are averaged within each subject before statistical comparisons. The supplementary material (Appendices A--K) gives the additional figures and tables.

\section{Experimental Results and Analysis}
\label{sec:results}
This section describes the measurements taken at each stage of the pipeline, along with the results and analysis.

\subsection{Zero-Filled Baseline Degradation}
\label{sec:res_baseline}
To obtain baseline values, we first measure how much undersampling degrades the zero-filled images by comparing them with the fully sampled images before encoding. The zero-filled rows of \cref{tab:recon} show that image quality decreased steadily with acceleration: SSIM fell from 0.918 at $R=2$ to 0.637 at $R=14$, PSNR decreased from 34.7\,dB to 22.2\,dB, and NMSE rose from 0.018 to 0.308. Brightness also decreased as acceleration increased because removing $k$-space lines discards part of the signal energy, which makes the zero-filled image darker overall.

The following sections compare the latent shift with these changes in PSNR, SSIM and NMSE. \cref{tab:recon} also lists the original and adapted decoders, which are compared with this zero-filled baseline in \cref{sec:res_decode}.

\begin{table}[t]
\centering
\small
\setlength{\tabcolsep}{3pt}
\begin{tabular}{@{}l cccc@{}}
\toprule
Reconstruction method & SSIM & PSNR (dB) & NMSE & Brightness\\
\midrule
\multicolumn{5}{@{}l}{$R$=1}\\
Zero-filled            & -- & -- & -- & --\\
Decoder         & 0.749 & 26.98 & 0.102 & 0.983\\
Adapted decoder & 0.712 & 25.84 & 0.132 & 0.984\\
\midrule
\multicolumn{5}{@{}l}{$R$=2}\\
Zero-filled            & 0.918 & 34.66 & 0.018 & 0.982\\
Decoder         & 0.730 & 26.56 & 0.113 & 0.900\\
Adapted decoder & 0.704 & 25.81 & 0.133 & 0.981\\
\midrule
\multicolumn{5}{@{}l}{$R$=4}\\
Zero-filled            & 0.788 & 27.70 & 0.086 & 0.965\\
Decoder         & 0.667 & 24.44 & 0.179 & 0.778\\
Adapted decoder & 0.673 & 25.06 & 0.158 & 0.983\\
\midrule
\multicolumn{5}{@{}l}{$R$=8}\\
Zero-filled            & 0.683 & 23.77 & 0.212 & 0.909\\
Decoder         & 0.588 & 21.70 & 0.338 & 0.636\\
Adapted decoder & 0.622 & 23.53 & 0.225 & 0.994\\
\midrule
\multicolumn{5}{@{}l}{$R$=14}\\
Zero-filled            & 0.637 & 22.15 & 0.308 & 0.824\\
Decoder         & 0.532 & 19.85 & 0.516 & 0.450\\
Adapted decoder & 0.578 & 22.08 & 0.319 & 0.987\\
\bottomrule
\end{tabular}

   \caption{Heart-box image quality of zero-filled and decoded images (mean over subjects; raw SSIM). At $R=1$ the zero-filled image is the fully sampled reference, so its metrics are omitted.}
\label{tab:recon}
\end{table}

\subsection{Latent Degradation Scaling Model (LDSM)}
\label{sec:res_law}

\begin{figure}[t]
\centering
\includegraphics[width=\linewidth]{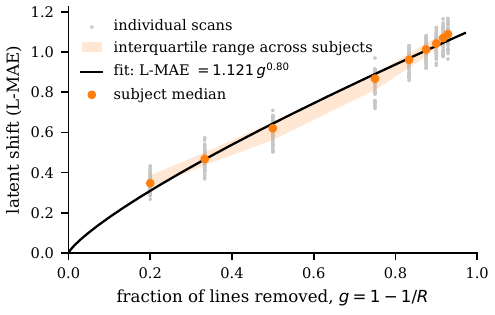}
\caption{L-MAE vs.\ fraction of $k$-space lines removed. The power law is fitted to 477 scan-level values (53 scans, nine accelerations) and explains 96\% of the variation.}
\label{fig:law}
\end{figure}

To address RQ1, we characterize how global latent-space displacement scales with the fraction of k-space measurements removed. L-MAE was evaluated across all 53 cardiac cine MRI series at nine acceleration factors (\cref{fig:law}).

In every scan, L-MAE increased with $g$, the fraction of phase-encoding lines removed. This systematic relationship motivates the Latent Degradation Scaling Model (LDSM), an empirical power-law formulation fitted by nonlinear least squares to all 477 scan-level observations:

\begin{equation}
\mathrm{L\text{-}MAE} = ag^{p} = 1.121g^{0.80}.
\end{equation}

Here, $a$ represents the extrapolated latent displacement at complete measurement removal, and $p$ is a dimensionless scaling exponent characterizing representation sensitivity to undersampling. The LDSM explained 96\% of the observed variation in L-MAE, with an exponent of $p=0.80$ (95\% CI: 0.78--0.84).

When evaluated on held-out subjects, the LDSM predicted L-MAE more accurately than hyperbolic, logarithmic, and exponential formulations. Although a linear alternative provided slightly better predictive accuracy, the LDSM satisfies the physically meaningful boundary condition of zero latent displacement when no measurements are removed.

\begin{figure*}[t]
\centering
\includegraphics[width=\linewidth]{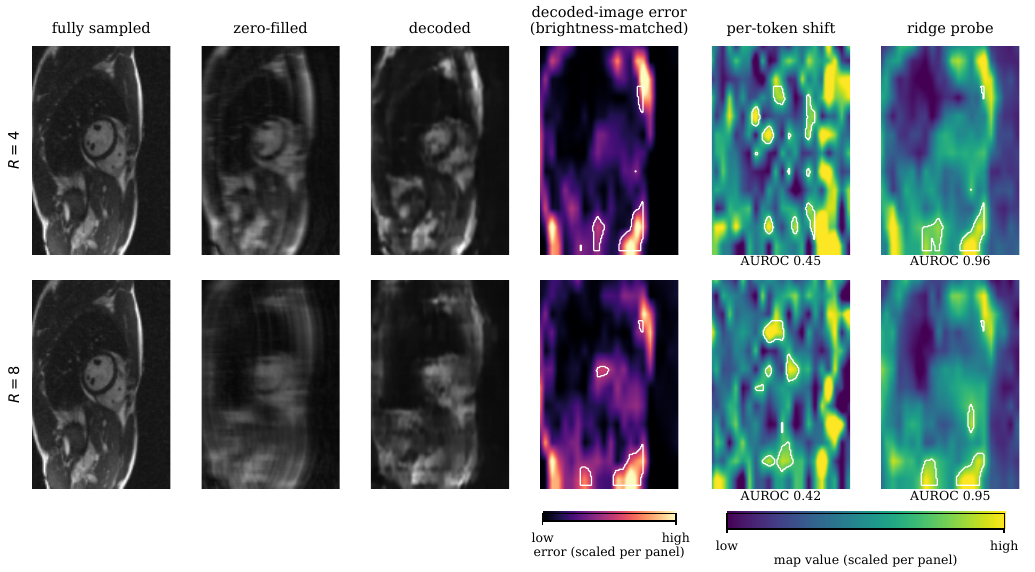}
\caption{\textbf{Effects of $k$-space undersampling on reconstruction, representation, and error localization.} One frame of a representative cine (ridge-probe AUROC closest to the median over scans) at $R=4$ and $R=8$. Decoded-image error and per-token shift use the fully sampled reference; the probe map uses undersampled tokens only. AUROC is computed over the whole cine in the heart box.}
\label{fig:maps}
\end{figure*}

\subsection{Latent Shift vs.\ Image Degradation}
\label{sec:res_metrics}
Returning to RQ1, we next ask whether the latent shift tracks image degradation. Because L-MAE is computed over the whole image, PSNR, NMSE and SSIM are measured here over the whole FOV rather than the heart box used in \cref{sec:res_baseline}. Brightness is not compared with the latent shift; rather, it is reported as a diagnostic of intensity loss for the zero-filled and decoded images in \cref{sec:res_baseline,sec:res_decode}. For each scan and acceleration, the undersampled tokens were also decoded back to images with the Vision Transformer decoder trained on fully sampled tokens, and the metrics were plotted against the latent shift for both the zero-filled and the decoded images (Supp.\ Fig.~S3). To test whether the shift tracks image quality as undersampling increases within the same scan, we used repeated-measures correlation (rm-$r$), which measures how closely two quantities change together within each scan while removing overall differences between scans.
\begin{itemize}
\item \textbf{Zero-Filled Images.} Within each scan, the latent shift was strongly correlated with all three metrics.
\begin{itemize}[label=--]
    \item SSIM stayed close to 1 for small latent shifts (mild acceleration), indicating that the zero-filled images remained close in structure to the fully sampled images. It then dropped more quickly at larger shifts (rm-$r=-0.977$).
    \item PSNR fell almost linearly as the shift grew and had the most linear relationship with it (rm-$r=-0.994$ over the FOV and $-0.992$ in the heart box). The latent shift therefore tracked PSNR more closely than SSIM. In the heart box, $|\text{rm-}r|$ was 0.992 for PSNR and 0.970 for SSIM, and resampling subjects gave a 95\% confidence interval (CI) of 0.012 to 0.031 for this difference.
  \item NMSE rose with the shift (rm-$r=+0.907$). Because each scan's reference is fixed, the logarithm of NMSE is a rescaled PSNR and gives the same within-scan correlation as PSNR, suggesting that the shift grows with the logarithm of the image error.
  
\end{itemize}

Adding L-MAE to the acceleration reduced the held-out PSNR error by only 0.075\,dB (95\% CI $-0.03$ to 0.17) and did not improve SSIM or log NMSE (Supp.\ Tab.~S3).

\item \textbf{Decoded Images.} The decoded images followed a different pattern. Their correlations with the shift were weaker: PSNR rm-$r=-0.94$, NMSE $+0.87$ and SSIM $-0.95$. PSNR, NMSE and SSIM changed little until the latent shift reached an L-MAE of about 0.6 to 0.7, which corresponds to approximately $R=2$, the point at which half of the phase-encoding lines are removed. We therefore use $R=2$ to separate mild from higher accelerations.\\

When $R\le2$, at least half of the lines are retained including a contiguous central block, so the zero-filled image remains consistent with the fully sampled image, with an NMSE of 0.003, a PSNR of 43.7\,dB and an SSIM of 0.98 at $R=1.25$. The decoded image, however, reached only 27.4\,dB PSNR at the same acceleration, which is about the same PSNR as when the decoder reconstructs fully sampled tokens with no undersampling at all.   This level acts as a quality ceiling, the fully sampled decoding baseline (\cref{sec:decoder}). Because decoded quality was already at this ceiling, the small amount of undersampling at $R\le2$ had little additional effect. \\

When $R>2$, undersampling lowered decoded quality below the ceiling. As acceleration increased, PSNR and SSIM decreased, and NMSE increased. Overall, over the whole FOV, from $R=1.25$ to $R=14$, PSNR decreased from 27.4\,dB to 19.8\,dB, SSIM from 0.81 to 0.60, and NMSE rose from 0.11 to 0.58, with most of the decline occurring above $R=2$. By $R=4$, decoded quality had fallen below the fully sampled decoding baseline in every subject (Supp.\ Tab.~S5).
\end{itemize}

\subsection{Reconstruction from Frozen Tokens}
\label{sec:res_decode}
To answer RQ2, the undersampled tokens were decoded back to images with the Vision Transformer decoder and compared with the fully sampled and zero-filled images at each acceleration. These results show how much of the original signal the frozen tokens retain, and whether decoding them can match or improve on the zero-filled reconstruction. 
\begin{itemize}[label=\textbullet]
    \item \textbf{Decoded vs.\ zero-filled images.} At every undersampling rate $R$, the zero-filled image was closer to the fully sampled image than the decoded image was, in nearly every subject and for all three metrics. Decoded images also darkened as undersampling increased, with heart brightness falling from 0.98 at $R=1$ to 0.45 at $R=14$.
\item \textbf{Decoder adaptation.} To see whether the decoder could learn to handle undersampling, we fine-tuned it for 20 more epochs on tokens from the training subjects at full sampling and at all accelerations, still using the fully sampled images as targets. This removed the darkening, keeping brightness between 0.98 and 1.00 at every acceleration, and improved on the original decoder (\cref{tab:recon}, Adapted decoder). For $R\geq6$, heart PSNR rose by at least 1.4\,dB and raw SSIM by at least 0.025. After brightness and contrast were matched, however, the gain was small (matched SSIM 0.579 to 0.589 at $R=8$), so adaptation mainly corrected brightness rather than restoring structure (Supp.\ Fig.~S8). From $R=8$, no significant PSNR difference from the zero-filled reconstruction was detected, although raw SSIM remained lower. From $R=10$, its brightness-matched SSIM exceeded that of the zero-filled reconstruction ($p\leq0.03$, uncorrected), the only setting in which an image decoded from the frozen tokens surpassed it on any metric.
\end{itemize}
\begin{table}[t]
\centering
\footnotesize
\setlength{\tabcolsep}{2.6pt}
\begin{tabular}{@{}l ccc cc@{}}
\toprule
 & & & & \multicolumn{2}{c}{Gain (AUROC)}\\
\cmidrule(l){5-6}
Error map & AUROC & AUPRC & P@10\% & Diff. & 95\% CI\\
\midrule
Ridge probe              & 0.911 & 0.572 & 0.550 & -- & --\\
Disagreement map         & 0.903 & 0.648 & 0.607 & $+0.014$ & .004, .025\\
Image statistics         & 0.883 & 0.524 & 0.489 & $+0.036$ & .025, .048\\
Position only            & 0.769 & 0.263 & 0.225 & $+0.214$ & .145, .298\\
Per-token shift          & 0.435 & 0.092 & 0.060 & $+0.475$ & .452, .498\\
\midrule
Best image-based & 0.931 & 0.675 & 0.608 & -- & -- \\
\quad + probe & 0.934 & 0.671 & 0.610 & $+0.015$ & .002, .033 \\
Shift, sign from train & 0.565 & 0.131 & 0.126 & $+0.132$ & .099, .166 \\
\bottomrule
\end{tabular}
\caption{Localization of the largest decoded-image errors in the heart box. Values are medians over 26 subjects. Gains are mean paired differences over subjects (upper rows: ridge probe minus that map; lower rows: each map minus the map it extends), so they need not equal the difference between displayed medians.}
\label{tab:loc}
\end{table}

\subsection{Error Localization and Guided Reconstruction}
\label{sec:res_maps}
Finally, we address RQ3 by testing whether the frozen tokens can locate errors in the decoded image and help guide reconstruction. Raw per-token shift magnitude was an unreliable error score (\cref{fig:maps,tab:loc}): its AUROC for the 10\% of patches with the largest error was below chance at mild acceleration (0.35 at $R=1.25$), where the tokens that moved most tended to have the smallest error, and near chance at $R=14$. The ridge probe localized error well on held-out subjects (heart AUROC 0.88--0.93 across $R$).

The probe outperformed position (AUROC $+0.21$, 26/26 subjects) and decoded-image statistics ($+0.04$, 24/26 subjects). However, the zero-filled/decoded disagreement had higher AUPRC and precision, and the best image-based combination of position, image statistics and disagreement outperformed the probe on all three measures. Adding the probe to this combination raised AUROC slightly ($+0.015$, 95\% confidence interval 0.002--0.033) but not AUPRC or precision. The disagreement map nearly equals the error at $R\le2$, where the zero-filled image is close to the reference, but degrades with acceleration, so the probe outperforms it from $R=6$ (Supp.\ Fig.~S9). The tokens therefore contain error information that a linear probe can recover, but it adds little beyond strong image-based cues.

Using these maps to guide reconstruction gave little benefit. Error-guided blending of the decoded and zero-filled images placed 82--99\% of the weight on the zero-filled image and improved matched SSIM by at most 0.018 with any map.

\subsection{Ablation Study}
\label{sec:res_ablation}

\Cref{tab:ablation} evaluates the sensitivity of the proposed framework
to variations in sampling patterns, temporal context, encoder
architecture, feature-distance measures, and error predictors.
Except for the field-strength analysis, these experiments
do not use a decoder, so their error targets correspond to
zero-filled reconstruction errors and are not directly
comparable with the decoded-image errors in Table~2.

The LDSM consistently characterized global latent displacement
across all evaluated sampling-mask, temporal-context, and
encoder variants, with coefficients of determination ranging
from 0.91 to 0.96. Although the scaling exponent varied across
experimental configurations, the systematic relationship between
physical measurement degradation and latent displacement was
preserved. Uniform random sampling and V-JEPA 2 exhibited
earlier saturation, indicating that the scaling parameters
depend on both the sampling distribution and encoder
architecture.

\textbf{Field strength.}
The LDSM exhibited consistent degradation-sensitive behavior
across 0.55, 1.5, and 3~T acquisitions, with coefficients of
determination ranging from 0.96 to 0.98 and scaling exponents
of 0.75, 0.81, and 0.86, respectively. Within-scan correlations
between latent displacement and PSNR remained strong across
all field strengths ($|\mathrm{rm}\text{-}r|=0.989$--$0.994$).
Training the error predictor on two field strengths and
evaluating it on the third changed its AUROC by at most
0.011 relative to the two-fold probe. These findings demonstrate
consistency across the evaluated acquisition conditions while
indicating that the LDSM parameters remain configuration-dependent
(Supp. Tab.~S9).

\begin{table}[t]
\centering
\footnotesize
\setlength{\tabcolsep}{2.4pt}
\begin{tabular}{@{}l cc c cc cc@{}}
\toprule
 & \multicolumn{2}{c}{Power law} & $|$rm-$r|$ & \multicolumn{2}{c}{Shift AUROC} & \multicolumn{2}{c}{Probe AUROC}\\
\cmidrule(lr){2-3}\cmidrule(lr){4-4}\cmidrule(lr){5-6}\cmidrule(l){7-8}
Variant & $p$ & Fit & PSNR & $R=2$ & $R=8$ & $R=2$ & $R=8$ \\
\midrule
V-JEPA 2.1 & 0.80 & 0.95 & 0.990 & 0.45 & 0.47 & 0.91 & 0.89\\
\midrule
\addlinespace[2pt]
\multicolumn{8}{@{}l}{\textit{Sampling mask}}\\
\quad Uniform random & 0.35 & 0.91 & 0.972 & 0.51 & 0.50 & 0.75$^\dagger$ & 0.74$^\dagger$\\
\quad Equispaced     & 0.77 & 0.95 & 0.991 & 0.46 & 0.49 & 0.91 & 0.91\\
\midrule
\addlinespace[2pt]
\multicolumn{8}{@{}l}{\textit{Temporal context}}\\
\quad 16 frames      & 0.79 & 0.96 & 0.991 & 0.45 & 0.47 & 0.91 & 0.88\\
\quad 2 frames       & 0.82 & 0.96 & 0.990 & 0.47 & 0.50 & 0.92$^\dagger$ & 0.88$^\dagger$\\
\midrule
\addlinespace[2pt]
\multicolumn{8}{@{}l}{\textit{Encoder}}\\
\quad V-JEPA~2       & 0.41 & 0.96 & 0.993 & 0.51 & 0.56 & 0.85$^\dagger$ & 0.81$^\dagger$\\
\quad DINOv2 per frame & 0.68 & 0.95 & 0.982 & 0.47 & 0.52 & 0.88 & 0.90\\
\midrule
Zero-filled intensity       & -- & -- & -- & -- & -- & 0.83 & 0.87\\
\bottomrule
\end{tabular}
\caption{Ablation results. Power law: exponent $p$ and fit (fraction of the variation in L-MAE explained), recomputed in the ablation pipeline. $|\text{rm-}r|$: within-scan correlation of the shift with PSNR. AUROC at $R=2$ and $R=8$ for locating the zero-filled image's error (no decoder). $^\dagger$: differs from V-JEPA 2.1 (Wilcoxon signed-rank, $p<0.05$, uncorrected).}
\label{tab:ablation}
\end{table}

\section{Discussion}

The experimental framework characterizes how controlled physical measurement degradation propagates into learned visual representations. Three principal findings emerge from this investigation.

\begin{itemize}

\item \textbf{Predictable latent-space degradation.}
Despite being pretrained on natural video, the frozen V-JEPA 2.1 encoder exhibits a systematic response to incomplete MRI measurements. The proposed LDSM quantitatively characterizes this relationship, explaining 96\% of the observed variation in global latent displacement. Consistent behavior across experimental configurations suggests that degradation sensitivity extends beyond a single encoder or acquisition condition, although latent displacement provides limited additional predictive information beyond acceleration alone.

\item \textbf{Distinction between sensitivity and localization.}
Global latent displacement and localized reconstruction error detection represent distinct properties of learned visual representations. Although per-token displacement is an unreliable direct error indicator, linear probing demonstrates that spatial error information remains accessible within frozen representations. Strong image-domain controls, however, provide comparable or superior localization performance.

\item \textbf{Image recoverability from frozen representations.}
Decoder experiments demonstrate that frozen spatiotemporal representations retain recoverable image-domain information. Adaptation to undersampled representations substantially reduces intensity bias, with PSNR approaching the zero-filled baseline at high acceleration factors. Nevertheless, reconstruction fidelity remains limited, and the present experiments cannot distinguish information discarded by the encoder from limitations in decoder capacity or training.

\item \textbf{Limitations and future work.}
This study uses one public dataset, one evaluation slice per series, retrospective Cartesian undersampling, temporally fixed masks, and frame-wise image-quality metrics. Reference-derived intensity normalization, indirect dependence of probe training targets on test sessions, differences between probe and control configurations, and session-level rather than verified patient-level partitioning further limit interpretation. Future work should investigate independent datasets, time-varying sampling, reference-independent normalization, randomly initialized encoders, and decoders of varying capacity.
\end{itemize}

\section{Conclusion}
This study establishes a quantitative framework for characterizing the propagation of physical measurement degradation into learned spatiotemporal visual representations. The proposed Latent Degradation Scaling Model (LDSM) describes the systematic relationship between k-space undersampling and global latent displacement, explaining 96\% of the observed variation. Experimental findings further distinguish global degradation sensitivity, spatial error localization, and image recoverability within frozen representations. Although reconstruction fidelity and the incremental benefits of latent-based error localization remain limited, these findings advance the understanding of pretrained vision architectures in computational imaging and provide a foundation for representation-aware reconstruction and reliability assessment in accelerated MRI.

\section{LLM Usage Statement}
Anthropic Claude and OpenAI ChatGPT assisted with writing and debugging the analysis code and manuscript editing. The authors designed the study, ran all experiments, verified all reported results against their code outputs, and take full responsibility for the content.

\section*{Acknowledgments}
{This work was supported in part by Title III funding.}

{
    \small
    \bibliographystyle{ieeenat_fullname}
    \bibliography{refs}
}

\end{document}



\begin{center}
{\Large\bfseries From Undersampling to Latent Shifts:
Characterizing Spatiotemporal Degradation Sensitivity
of a Frozen V-JEPA Encoder\\
in Accelerated Cardiac Cine MRI\par}

\vspace{0.5em}

{\large Supplementary Material\par}

\vspace{1em}

\begin{tabular}{ccc}
Christina Washington &
Kishor Gupta, Ph.D. &
Khalil Shujaee, Ph.D. \\
{\small\textit{Dept. of Cyber Physical Systems}} &
{\small\textit{Dept. of Cyber Physical Systems}} &
{\small\textit{Dept. of Cyber Physical Systems}} \\
{\small\textit{Clark Atlanta University}} &
{\small\textit{Clark Atlanta University}} &
{\small\textit{Clark Atlanta University}} \\
{\small Atlanta, Georgia, USA} &
{\small Atlanta, Georgia, USA} &
{\small Atlanta, Georgia, USA} \\
{\small ORCID: 0009-0001-4893-6540} &
{\small kgupta@cau.edu} &
{\small kshujaee@cau.edu}
\end{tabular}

\end{center}

\vspace{0.5em}

\appendix

This supplement contains the additional figures and tables cited in the main paper, followed by reconstruction examples, the strongest localization comparisons and the full experimental protocol (\cref{sup:protocol}). All results use the same 53 series from 26 subjects and the same two-fold split. Two kinds of result appear. Predictive results (decoders, probes, localization controls and held-out curve errors) are always measured on subjects that were not used to fit the model. Descriptive results (curves fitted to all scans, correlations and summary statistics) describe the whole cohort and involve no held-out prediction; captions say which is which. Unless a caption says otherwise, image quality is measured in the heart box against the fully sampled image, and results are averaged over each subject's scans before being summarized across subjects.

\section{Image quality at all accelerations}
\label{sup:quality}

\begin{figure}[H]
\centering
\includegraphics[width=0.6\linewidth]{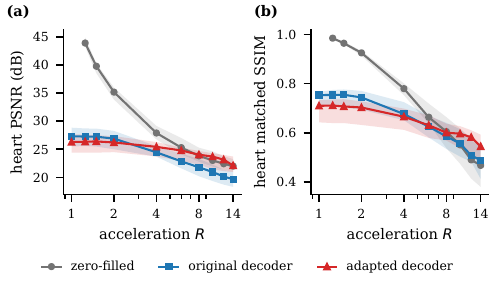}
\caption{Zero-filled, original-decoder and adapted-decoder images compared with the fully sampled image, heart box: (a) PSNR and (b) brightness-matched SSIM against acceleration. Adaptation lowers quality at $R\le2$ and raises it at high $R$, where the adapted decoder approaches the zero-filled PSNR and exceeds its brightness-matched SSIM. Lines: median over subjects; bands: interquartile range.}
\label{fig:sup_recon}
\end{figure}

\Cref{tab:sup_quality} extends Table~1 of the paper to all nine accelerations, and \cref{fig:sup_recon} plots the same comparison with its spread across subjects. Example images are shown in \cref{sup:gallery}.

\begin{table}[H]
\centering
\footnotesize
\setlength{\tabcolsep}{4pt}
\begin{tabular}{@{}c ccc ccc ccc ccc@{}}
\toprule
 & \multicolumn{3}{c}{SSIM} & \multicolumn{3}{c}{PSNR (dB)} & \multicolumn{3}{c}{NMSE} & \multicolumn{3}{c}{Brightness}\\
\cmidrule(lr){2-4}\cmidrule(lr){5-7}\cmidrule(lr){8-10}\cmidrule(l){11-13}
$R$ & IFFT & Decoder & Adapted & IFFT & Decoder & Adapted & IFFT & Decoder & Adapted & IFFT & Decoder & Adapted\\
\midrule
1 & -- & 0.749 & 0.712 & -- & 26.98 & 25.84 & -- & 0.102 & 0.132 & -- & 0.983 & 0.984 \\
1.25 & 0.982 & 0.747 & 0.711 & 43.56 & 26.97 & 25.85 & 0.002 & 0.103 & 0.132 & 0.994 & 0.971 & 0.987 \\
1.5 & 0.961 & 0.743 & 0.710 & 39.19 & 26.89 & 25.89 & 0.006 & 0.105 & 0.131 & 0.989 & 0.945 & 0.984 \\
2 & 0.918 & 0.730 & 0.704 & 34.66 & 26.56 & 25.81 & 0.018 & 0.113 & 0.133 & 0.982 & 0.900 & 0.981 \\
4 & 0.788 & 0.667 & 0.673 & 27.70 & 24.44 & 25.06 & 0.086 & 0.179 & 0.158 & 0.965 & 0.778 & 0.983 \\
6 & 0.720 & 0.619 & 0.644 & 25.09 & 22.81 & 24.23 & 0.157 & 0.260 & 0.191 & 0.941 & 0.706 & 0.996 \\
8 & 0.683 & 0.588 & 0.622 & 23.77 & 21.70 & 23.53 & 0.212 & 0.338 & 0.225 & 0.909 & 0.636 & 0.994 \\
10 & 0.661 & 0.569 & 0.605 & 23.05 & 20.99 & 23.00 & 0.250 & 0.399 & 0.257 & 0.879 & 0.571 & 0.995 \\
12 & 0.650 & 0.551 & 0.593 & 22.59 & 20.31 & 22.58 & 0.277 & 0.464 & 0.284 & 0.852 & 0.494 & 0.983 \\
14 & 0.637 & 0.532 & 0.578 & 22.15 & 19.85 & 22.08 & 0.308 & 0.516 & 0.319 & 0.824 & 0.450 & 0.987 \\
\bottomrule
\end{tabular}
\caption{Heart-box image quality at all nine accelerations (mean over subjects; raw SSIM, not brightness-matched). IFFT: zero-filled reconstruction; Decoder: decoder trained on fully sampled tokens; Adapted: the same decoder fine-tuned on undersampled tokens. Brightness is the mean intensity relative to the fully sampled image (1 = equal). At $R=1$ the IFFT image equals the fully sampled image and is omitted.}
\label{tab:sup_quality}
\end{table}

\section{Latent shift and acceleration}
\label{sup:curves}

\begin{figure}[H]
\centering
\includegraphics[width=0.55\linewidth]{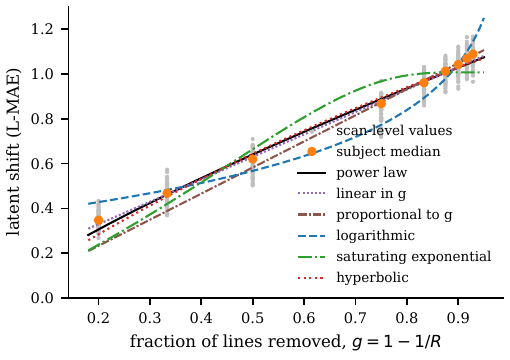}
\caption{Latent shift (L-MAE) against the fraction of lines removed, $g$, with the six candidate curves fitted to all scans. ``Proportional to $g$'' is the line through the origin: its slope is refitted with the intercept fixed at zero. Gray: individual scans; orange: subject medians.}
\label{fig:sup_curves}
\end{figure}

\Cref{fig:sup_curves} and \Cref{tab:sup_curves} compare the proposed Latent
Degradation Scaling Model (LDSM), an empirical power-law
formulation, with five alternative curves. Each curve is fitted to the 477 scan-level values (a descriptive fit) and then tested on data left out of the fit (a predictive test). A straight line in $g$ with a free intercept predicts slightly better than the power law over the tested range, $g=0.2$ to 0.93. Its intercept is not zero, so it implies a shift at $R=1$ where there is none; a straight line forced through zero, which like the power law respects that constraint, predicts clearly worse (held-out subject RMSE 0.070 \vs 0.056). Both the power law and the free line describe a shift that grows almost in proportion to the fraction of lines removed.

\begin{table}[H]
\centering
\footnotesize
\setlength{\tabcolsep}{3.5pt}
\begin{tabular}{@{}lcccc@{}}
\toprule
 & & \multicolumn{3}{c}{Held-out RMSE, leaving out one\ldots}\\
\cmidrule(l){3-5}
Curve & Fit & scan & subject & acceleration\\
\midrule
Linear in $g$ & 0.963 & 0.052 & 0.053 & 0.054\\
Power law in $g$ & 0.958 & 0.055 & 0.056 & 0.060\\
Hyperbolic & 0.952 & 0.059 & 0.060 & 0.065\\
Line through origin & 0.934 & 0.069 & 0.070 & 0.070\\
Logarithmic in $R$ & 0.934 & 0.069 & 0.070 & 0.081\\
Saturating exponential & 0.896 & 0.086 & 0.087 & 0.107\\
\bottomrule
\end{tabular}
\caption{Candidate curves for the latent shift. Fit: coefficient of determination over the 477 scan-level values. Held-out RMSE: error when predicting values left out of the fit (one scan, one subject or one acceleration at a time); lower is better. Linear in $g$: intercept 0.129 and slope 1.002; with this intercept the fitted line does not give zero shift at $R=1$. Line through origin: the same line with the intercept fixed at zero. Power-law parameters with subject-bootstrap 95\% intervals: scale 1.120 [1.100, 1.140], exponent 0.806 [0.777, 0.835], coefficient of determination 0.958 [0.949, 0.969] (0.993 over the nine subject medians).}
\label{tab:sup_curves}
\end{table}

\section{Latent shift and image quality}
\label{sup:quality_shift}

\begin{figure}[H]
\centering
\includegraphics[width=0.9\linewidth]{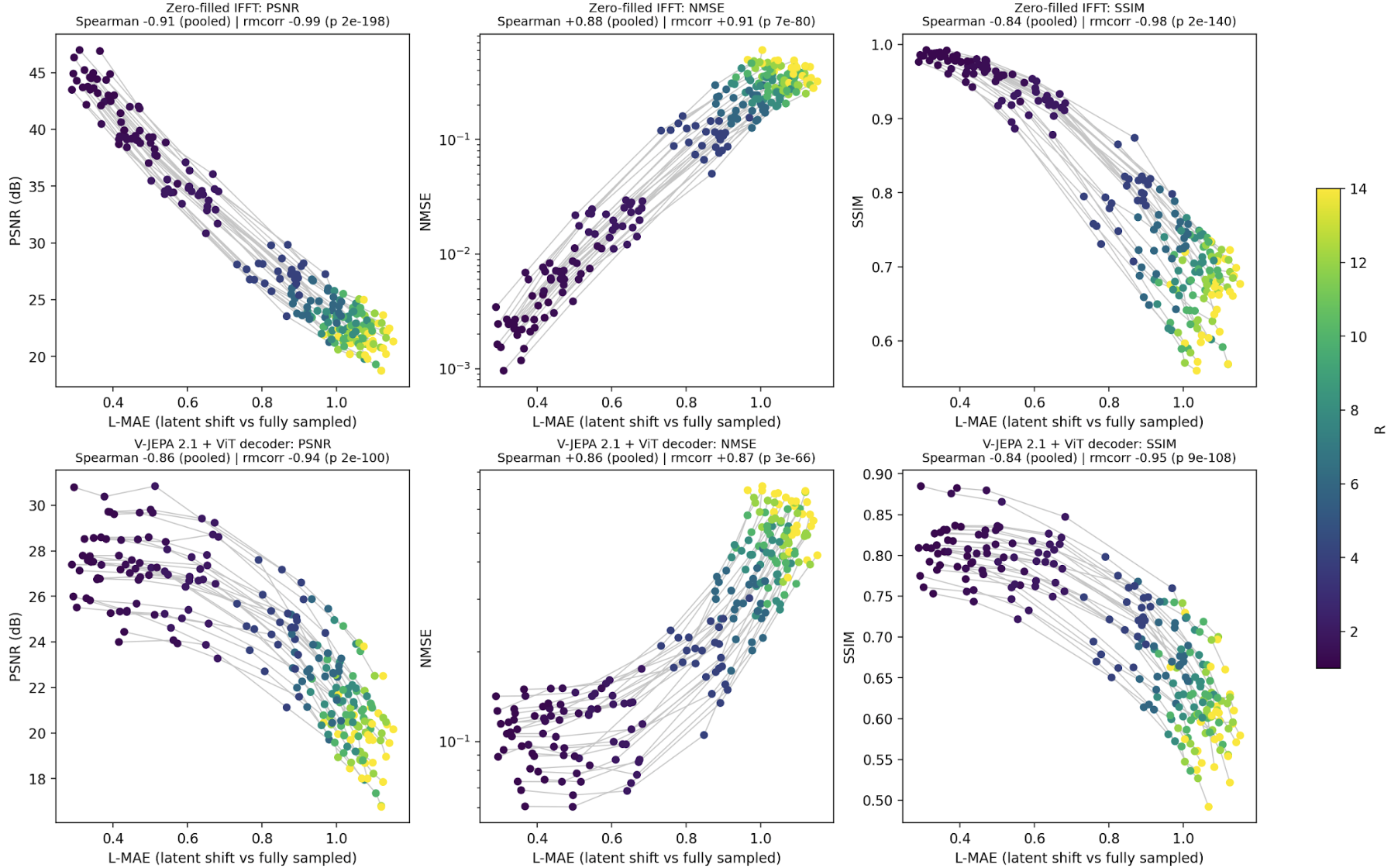}
\caption{Latent shift (L-MAE) against PSNR, NMSE and SSIM for the zero-filled (top) and decoded (bottom) images, whole field of view. Each point is one scan at one acceleration, colored by $R$; gray lines join the accelerations of one scan. Panel titles give the pooled Spearman correlation and the repeated-measures correlation, which measures agreement within scans.}
\label{fig:sup_lmae}
\end{figure}

\begin{figure}[H]
\centering
\includegraphics[width=0.85\linewidth]{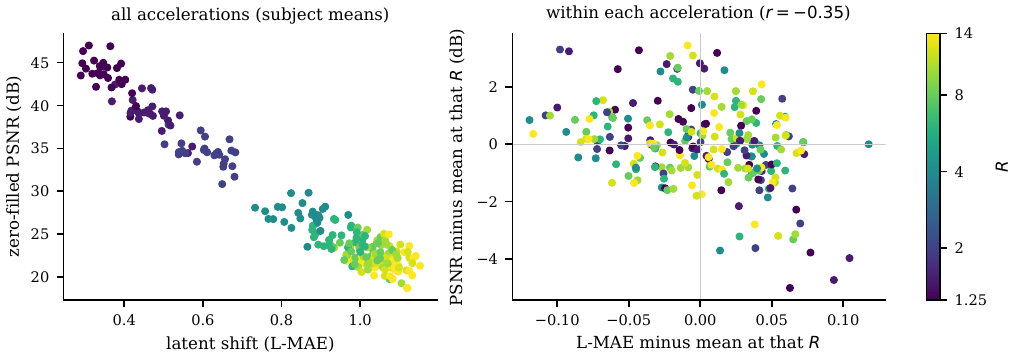}
\caption{Left: zero-filled PSNR against the latent shift over all accelerations (subject means), colored by $R$. Right: the same values after subtracting the mean at each acceleration. Across all accelerations the two are tightly linked; at a fixed acceleration the link is weak.}
\label{fig:sup_beyond}
\end{figure}

\Cref{fig:sup_lmae} shows how the latent shift follows each quality metric within a scan, for the zero-filled and the decoded images. \Cref{fig:sup_beyond,tab:sup_beyond} test whether the shift adds information about zero-filled image quality once the acceleration is known.

\begin{table}[H]
\centering
\footnotesize
\setlength{\tabcolsep}{2.2pt}
\begin{tabular}{@{}lccc@{}}
\toprule
Predictors & PSNR (dB) & SSIM & log$_{10}$ NMSE\\
\midrule
Acceleration only & 1.636 & 0.0405 & 0.127\\
Latent shift only & 1.694 & 0.0527 & 0.180\\
Accel.\ + latent shift & 1.562 & 0.0410 & 0.129\\
Accel.\ + realized $g$ & 1.643 & 0.0403 & 0.127\\
\midrule
Gain from the shift & 0.075 & $-0.0005$ & $-0.002$\\
\quad 95\% CI & [$-.03$, .17] & [$-.004$, .002] & [$-.004$, .000]\\
\midrule
Correlation within $R$ & $-0.35$ & 0.21 & $-0.02$\\
\quad 95\% CI & [$-.54$, $-.07$] & [$-.09$, .48] & [$-.27$, .25]\\
\bottomrule
\end{tabular}
\caption{Does the latent shift add information beyond the acceleration? Upper block: error of each predictor of zero-filled image quality on held-out subjects (leave-one-subject-out RMSE, whole field of view). The squared errors are averaged within each subject first, so every subject counts once; this is the same weighting the bootstrap uses. Acceleration only: the training-subject mean at each $R$. Latent shift only: a quadratic in L-MAE. Acceleration + latent shift: the mean at each $R$ plus one common slope on the shift's deviation from its training mean at that $R$; realized $g$ is used the same way. Gain: the first row minus the third, so positive means the shift reduces the error. Realized $g$: the fraction of lines actually removed after rounding. Lower block: correlation between the shift and each metric across subjects at a fixed acceleration, pooled over accelerations. Intervals are from a subject bootstrap.}
\label{tab:sup_beyond}
\end{table}

\section{Token-level model of the shift}
\label{sup:token}

Beyond the single L-MAE value, we tested whether the full change in each token can be predicted from the fully sampled tokens and the acceleration. Each model is fitted on one fold and tested on the other; images are decoded from the predicted tokens and compared with images decoded from the real undersampled tokens (\cref{tab:sup_token}).

\begin{table}[H]
\centering
\footnotesize
\setlength{\tabcolsep}{3pt}
\begin{tabular}{@{}lcccc@{}}
\toprule
 & Shift & & \multicolumn{2}{c}{Image \vs actual}\\
\cmidrule(l){4-5}
Model & explained & Cosine & SSIM & PSNR (dB)\\
\midrule
No shift (fully sampled tokens) & 0.000 & 0.000 & 0.790 & 26.4\\
Average shift added & 0.082 & 0.269 & 0.836 & 29.1\\
Per-channel scale and offset & 0.296 & 0.524 & 0.792 & 28.2\\
Linear map of each token & 0.461 & 0.667 & 0.889 & 31.0\\
\quad + row context & 0.474 & 0.677 & 0.893 & 31.1\\
Continuous in acceleration & 0.472 & 0.672 & 0.890 & 30.6\\
\bottomrule
\end{tabular}
\caption{Predicting the token-level shift on held-out subjects, mean over $R=2$--14. Shift explained: fraction of the squared shift accounted for (0 = no better than predicting no shift, 1 = exact). Cosine: cosine similarity between the predicted and actual shift. Image \vs actual: the image decoded from the predicted tokens compared with the image decoded from the real tokens. Row context adds the mean of the tokens in the same phase-encoding row. The last model uses one set of coefficients for all accelerations; fitted without $R=6$, 10 and 12, it explains 0.608 of the shift at those accelerations, against 0.610 when they are included.}
\label{tab:sup_token}
\end{table}

\section{Decoder baseline and adaptation}
\label{sup:decoder}

\Cref{tab:sup_rstar} gives the acceleration up to which decoded quality stays close to the image decoded from fully sampled tokens. \Cref{tab:sup_adapt} compares the decoder variants mentioned in Section~4.4 of the paper.

\begin{table}[H]
\centering
\footnotesize
\setlength{\tabcolsep}{2.5pt}
\begin{tabular}{@{}llccc@{}}
\toprule
Metric & Margin & Conservative & Average [95\% CI] & At $R=2$\\
\midrule
SSIM & 0.01 & 1.54 & 1.64 [1.53, 1.79] & 6/26\\
SSIM & 0.02 & 1.87 & 2.02 [1.85, 2.11] & 16/26\\
Matched SSIM & 0.01 & 1.88 & 2.10 [1.89, 2.26] & 17/26\\
Matched SSIM & 0.02 & 2.15 & 2.31 [2.15, 2.50] & 22/26\\
PSNR & 0.5\,dB & 1.80 & 2.04 [1.79, 2.15] & 16/26\\
PSNR & 1\,dB & 2.18 & 2.31 [2.17, 2.48] & 21/26\\
Brightness & 5\% & 1.47 & 1.61 [1.46, 1.84] & 9/26\\
Error map & 50\% & 2.10 & -- & --\\
\bottomrule
\end{tabular}
\caption{How far acceleration can increase before decoded quality falls clearly below the image decoded from fully sampled tokens (heart box). For each subject we compute the signed change in quality from the fully sampled decoding to the decoding at each $R$ (negative = worse), then interpolate linearly in $g$ between tested accelerations. Conservative: the highest $R$ at which the one-sided 95\% lower confidence bound of the mean signed change (subject bootstrap, 2,000 resamples) stays above minus the margin. Average: the $R$ at which the mean signed change itself reaches minus the margin, with a percentile bootstrap interval over subjects. At $R=2$: subjects whose loss stayed within the margin. At $R=4$ no subject stayed within any SSIM or PSNR margin. Error map: largest $R$ at which 90\% of heart patches increase their error by at most 50\%. These describe the tested decoder, not a clinical threshold.}
\label{tab:sup_rstar}
\end{table}

\begin{table}[H]
\centering
\footnotesize
\setlength{\tabcolsep}{2.6pt}
\begin{tabular}{@{}c cc cc cc cc@{}}
\toprule
 & \multicolumn{2}{c}{Original} & \multicolumn{2}{c}{Adapted} & \multicolumn{2}{c}{+ conditioning} & \multicolumn{2}{c}{+ mixing}\\
\cmidrule(lr){2-3}\cmidrule(lr){4-5}\cmidrule(lr){6-7}\cmidrule(l){8-9}
$R$ & SSIM & PSNR & SSIM & PSNR & SSIM & PSNR & SSIM & PSNR\\
\midrule
1 & 0.749 & 26.98 & 0.712 & 25.84 & 0.713 & 25.85 & 0.710 & 25.89 \\
2 & 0.730 & 26.56 & 0.704 & 25.81 & 0.705 & 25.81 & 0.700 & 25.79 \\
4 & 0.667 & 24.44 & 0.673 & 25.06 & 0.675 & 25.10 & 0.667 & 24.99 \\
8 & 0.588 & 21.70 & 0.622 & 23.53 & 0.623 & 23.55 & 0.612 & 23.36 \\
14 & 0.532 & 19.85 & 0.578 & 22.08 & 0.579 & 22.11 & 0.569 & 21.96 \\
\bottomrule
\end{tabular}
\caption{Decoder variants, heart box (mean over subjects; PSNR in dB). Original: decoder trained on fully sampled tokens. Adapted: fine-tuned on undersampled tokens. + conditioning: the adapted decoder also receives the zero-filled/decoded disagreement and the fraction of lines removed. + mixing: half of each training batch is fully sampled data. Neither addition recovers the loss at low acceleration.}
\label{tab:sup_adapt}
\end{table}

\section{Error localization by acceleration}
\label{sup:loc}

\begin{figure}[H]
\centering
\includegraphics[width=0.9\linewidth]{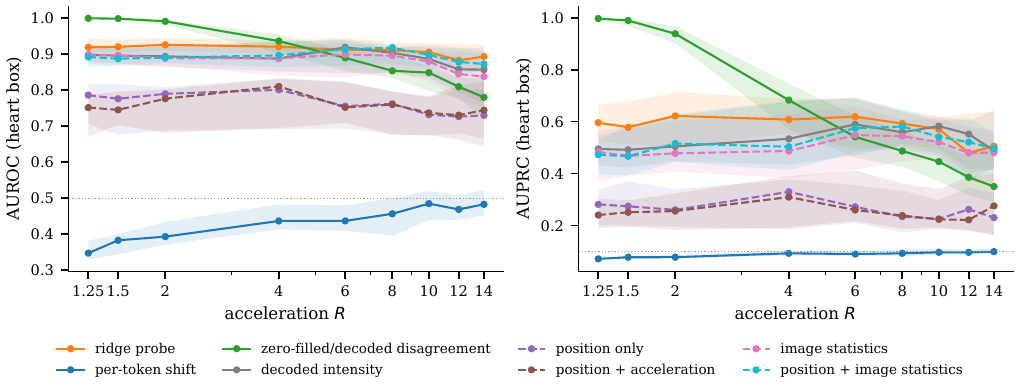}
\caption{Locating the 10\% of heart-box patches with the largest decoded-image error, at each acceleration: AUROC (left) and AUPRC (right). Solid lines: the ridge probe, the per-token shift, the zero-filled/decoded disagreement and decoded intensity; dashed lines: position and image-statistics controls fitted on the other fold. Lines: median over subjects; bands: interquartile range; dotted line: chance. The strongest comparisons are shown separately in \cref{fig:sup_paired}.}
\label{fig:sup_loc}
\end{figure}

Table~2 of the paper averages localization over accelerations. \Cref{fig:sup_loc,tab:sup_loc} show it at each acceleration. All scores are computed within each cine and acceleration, so a map gains nothing from separating mild from severe acquisitions. The heart box, and the position coordinates inside it used by the position-based controls, come from the fully sampled reference; they serve only to define the evaluation region and to build strong comparison baselines, which are therefore not reference-free methods. The probe itself uses only the undersampled tokens, although these share the reference-derived intensity scale described in \cref{sup:protocol}.

\begin{table}[H]
\centering
\footnotesize
\setlength{\tabcolsep}{3pt}
\begin{tabular}{@{}lccccccccc@{}}
\toprule
$R$ & 1.25 & 1.5 & 2 & 4 & 6 & 8 & 10 & 12 & 14\\
\midrule
Probe & 0.92 & 0.92 & 0.93 & 0.92 & 0.91 & 0.91 & 0.91 & 0.88 & 0.89\\
Shift & 0.35 & 0.38 & 0.39 & 0.44 & 0.44 & 0.46 & 0.48 & 0.47 & 0.48\\
Shift, sign & 0.65 & 0.62 & 0.61 & 0.56 & 0.56 & 0.54 & 0.52 & 0.53 & 0.52\\
Disagreement & 1.00 & 1.00 & 0.99 & 0.94 & 0.89 & 0.85 & 0.85 & 0.81 & 0.78\\
Best image-based & 0.98 & 0.98 & 0.97 & 0.94 & 0.93 & 0.92 & 0.91 & 0.90 & 0.88\\
\quad + probe & 0.97 & 0.97 & 0.96 & 0.95 & 0.93 & 0.93 & 0.92 & 0.90 & 0.90\\
\bottomrule
\end{tabular}
\caption{Heart-box AUROC at each acceleration (scans of a subject averaged, then median over subjects; predictive, held-out subjects). Probe: ridge probe on the undersampled tokens. Shift: per-token latent shift, larger taken as more error. Shift, sign: the same shift with its direction chosen at each acceleration on the other fold. Below 0.5, the tokens that moved most tended to have the smallest error. Disagreement: zero-filled/decoded disagreement. Best image-based: position, image statistics and disagreement; + probe: its rank average with the probe.}
\label{tab:sup_loc}
\end{table}

\section{Ablations}
\label{sup:ablation}

\begin{figure}[H]
\centering
\includegraphics[width=0.55\linewidth]{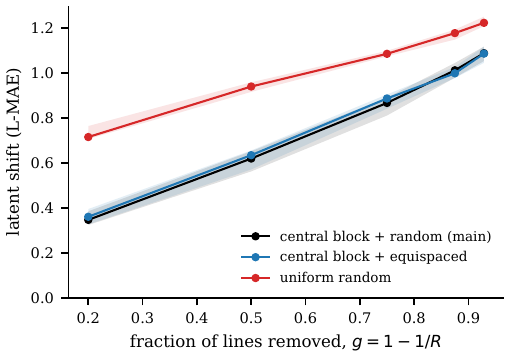}
\caption{Latent shift against the fraction of lines removed for three sampling masks. Uniform random lines, without a central block, shift the tokens much more at mild acceleration. Lines: median over subjects; bands: interquartile range.}
\label{fig:sup_masks}
\end{figure}

\begin{figure}[H]
\centering
\includegraphics[width=0.85\linewidth]{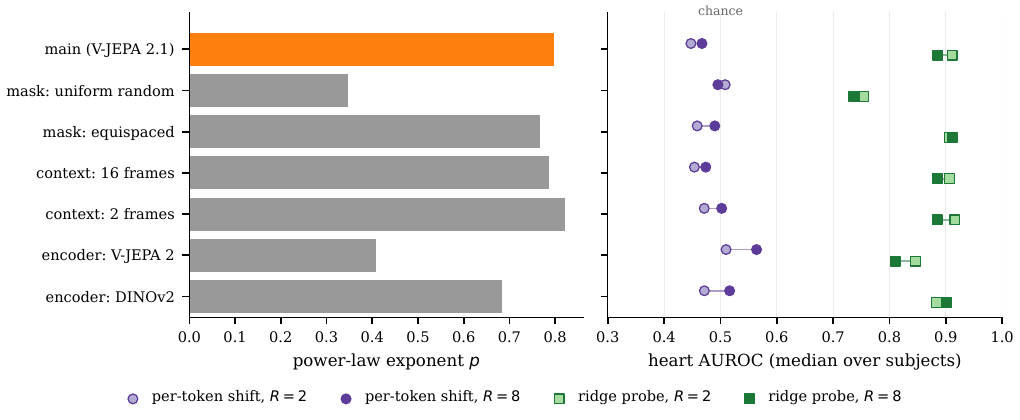}
\caption{Ablation summary. Left: power-law exponent for each variant (orange: main setup). Right: heart-box AUROC of the per-token shift (purple circles) and the ridge probe (green squares) at $R=2$ (light) and $R=8$ (dark), the accelerations of Table~3 in the paper, joined by a line for each variant; dotted line: chance.}
\label{fig:sup_ablation}
\end{figure}

\Cref{fig:sup_masks,fig:sup_ablation} show the ablations of Table~3 in the paper graphically, and \cref{tab:sup_measures} compares measures of the shift and forms of the probe. These ablations use the zero-filled image error, so no decoder is involved.

\begin{table}[H]
\centering
\footnotesize
\setlength{\tabcolsep}{4pt}
\begin{tabular}{@{}lccc@{}}
\toprule
\multicolumn{4}{@{}l}{\textit{Measure of the shift}}\\
 & Exponent & Fit & $|$rm-$r|$ with PSNR\\
\midrule
Mean absolute (L-MAE) & 0.80 & 0.953 & 0.990\\
Relative Euclidean & 0.74 & 0.954 & 0.989\\
Cosine distance & 1.73 & 0.953 & 0.966\\
\midrule
\multicolumn{4}{@{}l}{\textit{Form of the probe}}\\
 & \multicolumn{3}{c}{Heart AUROC at $R=2$ / $R=8$}\\
\midrule
Ridge, token only & \multicolumn{3}{c}{0.91 / 0.88}\\
Ridge, token + row context & \multicolumn{3}{c}{0.91 / 0.89}\\
One-hidden-layer network & \multicolumn{3}{c}{0.93 / 0.90}\\
\bottomrule
\end{tabular}
\caption{Alternative measures of the shift and forms of the probe (main setup). Exponent and fit: power law in $g$ and its coefficient of determination. $|$rm-$r|$: repeated-measures correlation with zero-filled PSNR, whole field of view. Cosine distance grows faster than linearly with $g$ and tracks PSNR less closely; a nonlinear probe or row context improves localization by at most 0.02 AUROC.}
\label{tab:sup_measures}
\end{table}

\section{Field strength}
\label{sup:field}

The cohort contains series acquired at 0.55, 1.5 and 3\,T. \Cref{tab:sup_field} repeats the main analyses separately for each field strength.

\begin{table}[H]
\centering
\footnotesize
\setlength{\tabcolsep}{2pt}
\begin{tabular}{@{}lccc@{}}
\toprule
 & 0.55\,T & 1.5\,T & 3\,T\\
\midrule
Series / subjects & 17 / 7 & 20 / 12 & 16 / 7\\
\midrule
\multicolumn{4}{@{}l}{\textit{Latent shift}}\\
Exponent & 0.75 [.72, .79] & 0.81 [.77, .84] & 0.86 [.82, .90]\\
Fit & 0.975 & 0.976 & 0.961\\
$|$rm-$r|$ with PSNR & 0.989 & 0.994 & 0.991\\
\midrule
\multicolumn{4}{@{}l}{\textit{Zero-filled PSNR (dB)}}\\
$R=4$ & 28.7 & 28.2 & 26.8\\
$R=14$ & 23.3 & 22.2 & 21.1\\
\midrule
\multicolumn{4}{@{}l}{\textit{Decoder, $R=1$}}\\
SSIM & 0.764 & 0.744 & 0.738\\
\midrule
\multicolumn{4}{@{}l}{\textit{Localization (heart AUROC)}}\\
Shift, $R=1.25$ / 14 & 0.39 / 0.45 & 0.34 / 0.49 & 0.36 / 0.51\\
Probe, $R=1.25$ / 14 & 0.90 / 0.92 & 0.93 / 0.85 & 0.93 / 0.92\\
Probe, other fields & 0.88--0.93 & 0.84--0.93 & 0.90--0.92\\
\bottomrule
\end{tabular}
\caption{Results by field strength (subject medians). Exponent (95\% CI) and fit: power law in $g$ fitted to each field separately. Probe, other fields: AUROC at $R=2$, 4, 8 and 14 when the probe is trained only on the two other field strengths; this differs from the two-fold probe by at most 0.011 at any acceleration. Kruskal--Wallis tests across field strengths found no difference in zero-filled PSNR ($p\ge0.32$) or decoder quality at $R=1$ ($p=0.17$).}
\label{tab:sup_field}
\end{table}

\section{Reconstruction examples}
\label{sup:gallery}

\begin{figure}[H]
\centering
\includegraphics[width=\linewidth]{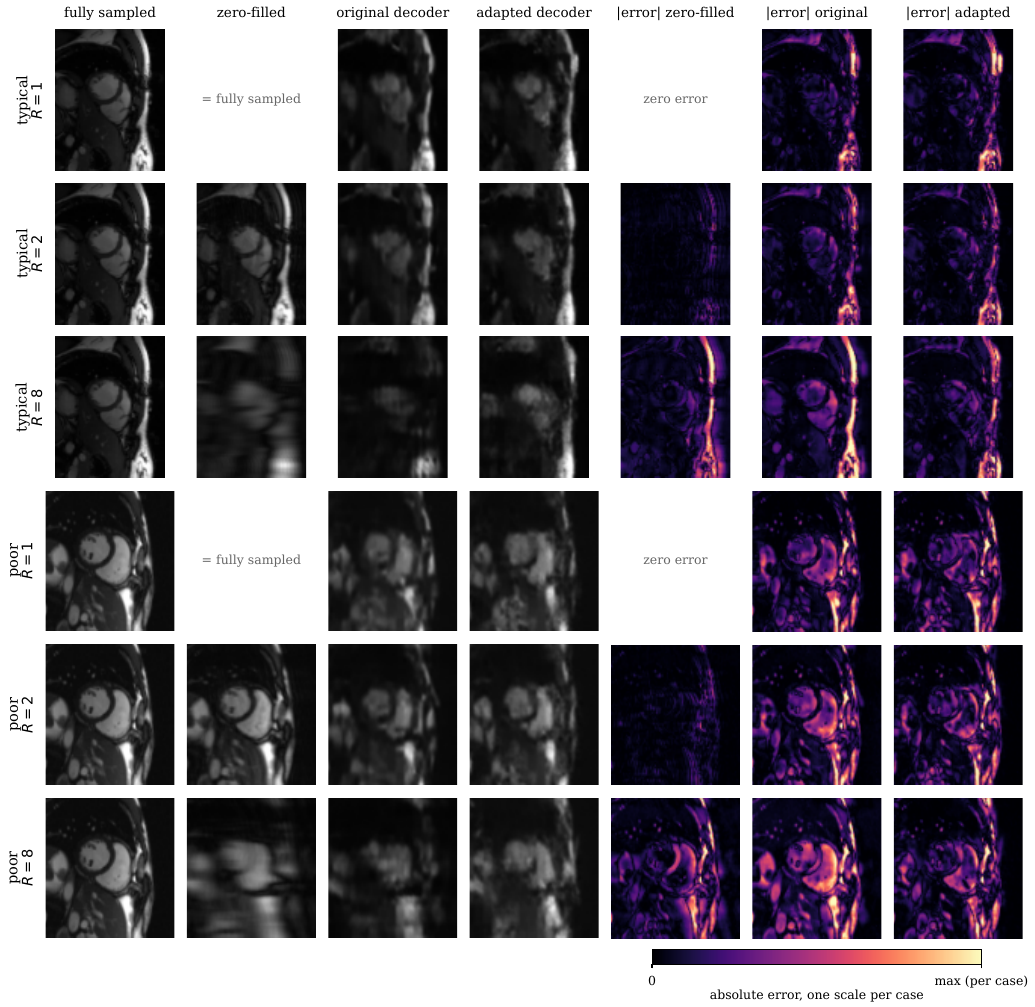}
\caption{Reconstruction examples, heart region, one cardiac frame. Rows: typical and poor case at $R=1$, 2 and 8. Columns: \ifadapted fully sampled, zero-filled, original-decoder and adapted-decoder images, then the absolute error of the zero-filled, original-decoder and adapted-decoder images against the fully sampled image (zero at $R=1$ for the zero-filled image, which equals the reference). Comparing the two decoder columns shows how much of adaptation's gain is restored structure rather than corrected brightness. \else fully sampled, zero-filled and decoded images (decoder trained on fully sampled tokens), then the absolute error of each reconstruction against the fully sampled image (zero at $R=1$ for the zero-filled image, which equals the reference). \fi All gray images of a case share the fully sampled image's window, and all error maps of a case share one color scale, so brightness loss and error magnitude can be compared across methods and accelerations. \ifadapted\else The adapted decoder is compared quantitatively in \cref{tab:sup_quality,tab:sup_adapt} and \cref{fig:sup_recon}.\fi}
\label{fig:sup_gallery}
\end{figure}

\Cref{fig:sup_gallery} shows a typical and a poor case, chosen by a fixed rule: the series whose original-decoder heart SSIM at $R=1$ is closest to the median over all 53 series, and the series with the lowest value. The $R=1$ rows show the decoding limitation before any undersampling: the decoded image already loses fine detail (heart SSIM 0.749 on average) although its brightness is nearly unchanged. Adaptation mainly corrects brightness: at $R=8$ it raises the heart-box brightness ratio from 0.64 to 0.99 but brightness-matched SSIM only from 0.579 to 0.589, and at $R=14$ from 0.479 to 0.535; at $R\le2$ it lowers matched SSIM (0.735 to 0.683 at $R=2$). In the gallery the adapted images are correspondingly brighter, while fine structures such as the myocardial border remain about as blurred as in the original decoder's images.

\section{Strongest localization comparisons}
\label{sup:paired}

\begin{figure}[H]
\centering
\includegraphics[width=0.9\linewidth]{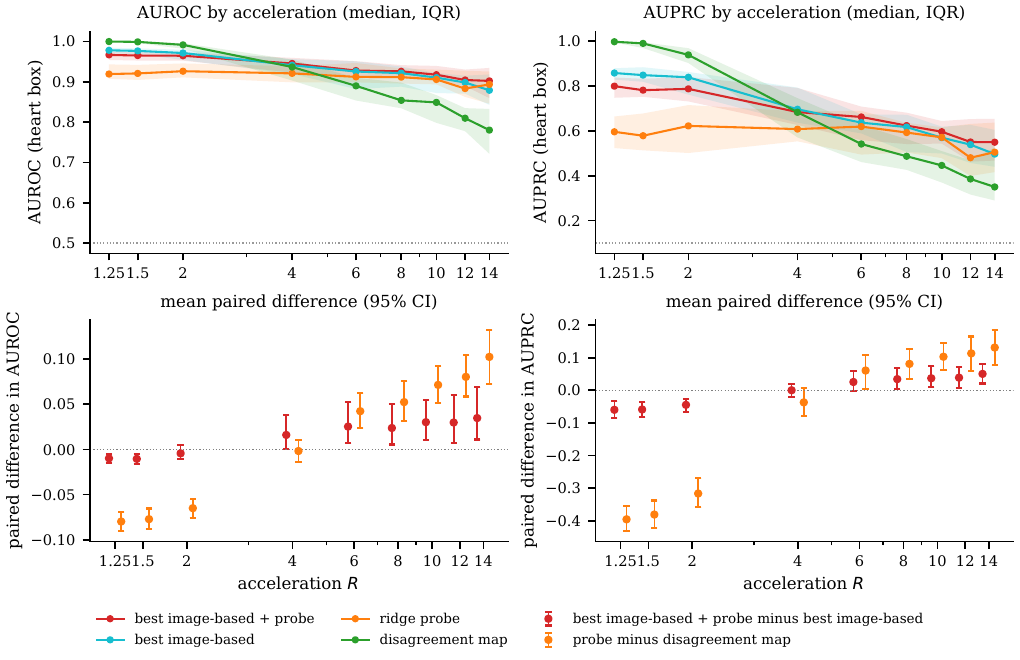}
\caption{Top: heart-box AUROC (left) and AUPRC (right) by acceleration for the best image-based map (position, image statistics and disagreement, fitted on the other fold), the same map combined with the probe (average of within-cine ranks, no fitting), the probe alone and the disagreement map (median over subjects, interquartile band). Bottom: mean paired difference over subjects with subject-bootstrap 95\% intervals; red: best image-based + probe minus best image-based; orange: probe minus disagreement map. The position coordinates in the best image-based map come from the reference-derived heart box, so it is an evaluation baseline rather than a reference-free method.}
\label{fig:sup_paired}
\end{figure}

The paper's conclusion about the tokens' added value rests on two comparisons: the best image-based map with and without the probe, and the probe against the zero-filled/decoded disagreement. \Cref{fig:sup_paired} shows both at each acceleration, with paired differences. The result depends on acceleration. At $R\le2$ the zero-filled image is almost identical to the reference, so its disagreement with the decoded image nearly equals the decoded image's error (AUROC 0.99--1.00), and adding the probe to the best image-based map slightly lowers its scores. From $R=4$ the disagreement map degrades (AUROC 0.78 at $R=14$), the probe outperforms it from $R=6$ (AUROC $+0.04$ to $+0.10$), and adding the probe improves the best image-based map (AUROC $+0.016$ to $+0.035$ for $R=4$--14; AUPRC $+0.03$ to $+0.05$ for $R=8$--14, intervals excluding zero). Averaged over all accelerations these opposite effects largely cancel, which is why Table~2 of the paper shows a small overall gain. The per-acceleration comparisons are exploratory and not corrected for multiple testing. Because the probe and the image-based controls were fitted differently (\cref{sup:protocol}), small differences between them may reflect the fitting procedure as well as the features, so we do not interpret the gains at high acceleration as evidence that the tokens carry complementary information.

\section{Reproducibility and statistical protocol}
\label{sup:protocol}

\paragraph{Data and splits.} The study uses the 53 fully sampled two-dimensional short-axis cine series of the OCMR dataset, from 26 imaging sessions at 0.55, 1.5 and 3\,T. Series from one session are treated as one subject. Sessions were assigned at random (seed 5) to two folds of 13 sessions (22 and 31 series). Every model is fitted on one fold and applied to the other, then the roles are swapped, so each series is evaluated once by models that never saw its session. Inner model selection (the probe's ridge penalty, blending weights) uses only the training fold. 

\paragraph{Reconstruction and preprocessing.} All evaluation uses the middle slice of each series with all of its cardiac phases; only the original decoder's training also uses other slices (see Decoder training). Each undersampled acquisition keeps the rounded number $n_y/R$ of phase-encoding lines ($n_y$: number of lines): half as a contiguous block at the center of $k$-space and the rest drawn at random outside the block, with a seed fixed per series and the same lines in every frame. Missing lines are set to zero and each coil image is reconstructed by a two-dimensional inverse Fourier transform; coils are combined by root-sum-of-squares. Readout oversampling is kept, so the outer quarter of each image at both ends of the readout direction contains no anatomy; the encoder sees the whole image, whereas all image metrics and patch-level analyses are restricted to the central half, which corresponds to the scanner field of view. All images of a series, fully sampled and undersampled, are divided by the maximum of its fully sampled cine and clipped to $[0,1]$. This reference-derived scale keeps intensities comparable across accelerations in this controlled study, but it means that the encoder inputs, and therefore the tokens the probe uses, carry information from the reference's intensity range; a deployed pipeline would need a scale computed from the undersampled data or fixed on training data, which we did not evaluate. For the encoder, frames are repeated in a loop to 64 frames, resized bilinearly to $384\times384$, copied to three channels and normalized with ImageNet statistics; each token covers a $16\times16$ patch over two consecutive clip frames. Clip frame $i$ is cine frame $i \bmod n_t$ ($n_t$: number of cardiac phases), so the loop repeats frame pairs; a tubelet is kept only the first time its pair of cine frames appears. When $n_t$ is odd, the pair that wraps from the last to the first phase is kept as well, and pairs shifted by one frame in the second pass are new pairs and are also kept. Each cine frame takes its tokens from the first kept tubelet that contains it.

\begin{figure}[H]
\centering
\includegraphics[width=0.85\linewidth]{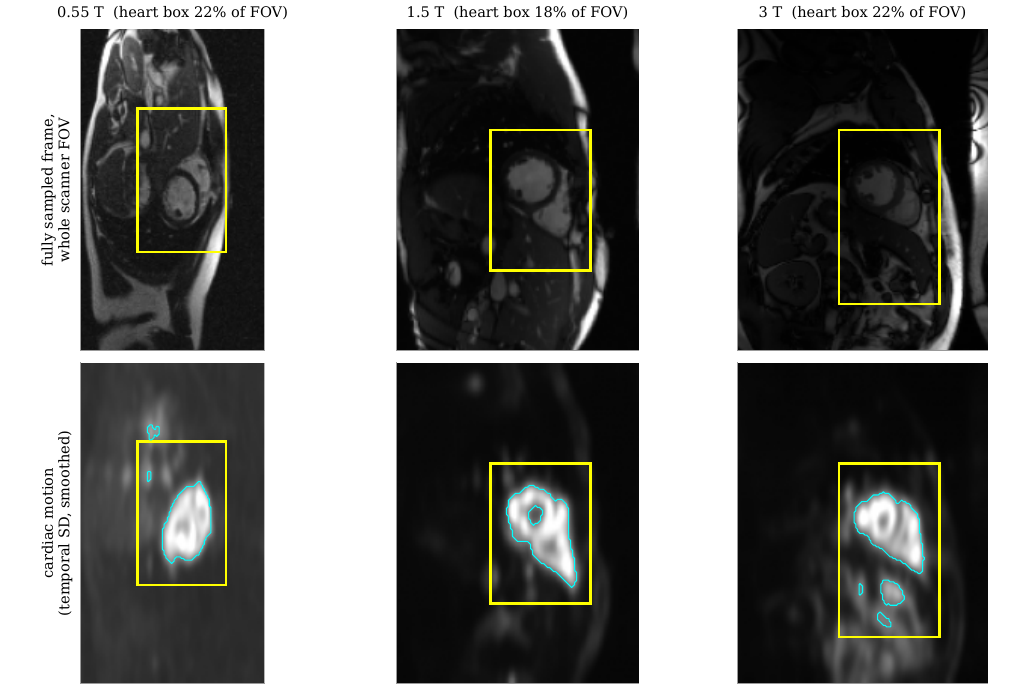}
\caption{Evaluation regions for one series per field strength (the series with the median heart-box size at that field). Top: a fully sampled frame over the whole scanner field of view, the region used for whole-image metrics, with the heart box in yellow. Bottom: the smoothed temporal standard deviation of the fully sampled cine (cardiac motion) from which the box is built; cyan: the 5\% of pixels with the most motion.}
\label{fig:sup_regions}
\end{figure}

\paragraph{Heart box.} The temporal standard deviation of the fully sampled cine is smoothed with a Gaussian of 4 pixels; pixels above its 95th percentile are kept; the box spans their motion-weighted 3rd to 97th percentile along each axis, is enlarged by 35\% of that extent on each side, and is limited to between 30\% and 75\% of each image dimension. The box is computed from the reference and used only for evaluation. \Cref{fig:sup_regions} shows it for one series per field strength. The whole scanner field of view is the full reconstructed image after readout oversampling is cropped.

\paragraph{Metrics.} All metrics are computed per frame inside the evaluated region and averaged over frames. PSNR uses a data range of 1. NMSE is the summed squared error divided by the summed squared reference. SSIM uses an $11\times11$ Gaussian window ($\sigma=1.5$, constants 0.01 and 0.03), with its map averaged over the region. Brightness is the ratio of mean intensities. Brightness matching maps a frame $y$ to $\mu_x+(\sigma_x/\sigma_y)(y-\mu_y)$, where $\mu$ and $\sigma$ are the mean and standard deviation of the frame and of the target frame $x$ inside the region, with $\sigma_y$ floored at $10^{-8}$ to avoid division by zero. Values are then clipped to $[0,1]$. For matched SSIM the statistics are computed inside the evaluated region; for the structural error map they are computed over the whole frame. In both cases the target is the reference, so these are evaluation quantities only. Error maps are averaged over each token's $16\times16$ patch and two frames. For localization, the 10\% of heart-box patches with the largest error are defined within each cine and acceleration, over all of its frames.

\paragraph{Decoder training.} The decoder (width 512, 6 layers, 8 heads, convolutional refinement head, about 20M parameters) is trained per fold on fully sampled tokens of up to six slices per training series (spread evenly through the stack and always including the middle slice, or all slices when a series has six or fewer). A random 10\% of the training-fold slices are held out whole for monitoring. The training sets contain 703 and 732 two-frame token blocks from 28 and 20 series, and the monitoring sets 84 and 86 blocks; the training folds contain 31 and 22 series. The remaining three and two series each have a single encoded slice, which fell in the monitoring set, so they contribute only to monitoring. No test-fold series is used in training, and no series
outside the 53 is used. Evaluation always uses the middle slice of the test series only. It uses AdamW (learning rate $3\times10^{-4}$, betas 0.9 and 0.95, weight decay 0.05), batch size 16, 3 warm-up epochs followed by cosine decay to $10^{-6}$, 60 epochs, the loss described in the paper and seed 5; the final epoch is used. Adaptation fine-tunes each fold's decoder for 20 epochs (learning rate $10^{-4}$, batch size 16, seed 0) on tokens of the training series' middle slice at $R=1$ and all nine accelerations, every condition equally represented, with fully sampled targets; the final epoch is used. The mixing variant draws half of each batch from the fully sampled training data.

\paragraph{Predictors.} The candidate curves are $a\,g^{p}$, $a+b\,g$, $b\,g$, $a+b\ln R$, $a\,(1-e^{-b(R-1)})$ and $a\,(R-1)/(b+R-1)$, fitted by nonlinear least squares. The probe is a ridge regression from each token, the mean of its grid row and a constant to the patch's structural error, fitted separately at each acceleration; its penalty is chosen from seven values ($10^{-5}$ to 10, scaled by the mean diagonal of the Gram matrix) by leave-one-subject-out error inside the training fold. The localization controls are ridge regressions (penalty 1, standardized features) on the within-cine error rank, fitted on the other fold: position is a cubic polynomial in the heart-box coordinates; image statistics are decoded intensity, its $3\times3$ local mean and variance, gradient magnitude and temporal standard deviation; each is also multiplied by $g$, and $g$ and $g^2$ are added. Combinations with the probe average the two maps' within-cine ranks. For the shift with its sign set on training data, the sign at each $R$ is chosen so that the training fold's median AUROC is at least 0.5.

\paragraph{Error-guided blending.} The blended image is a per-pixel weighted average of the zero-filled image and the decoded image matched, frame by frame over the whole field of view, to the zero-filled image's mean and standard deviation (the matching above with the zero-filled frame as target), with the weight on the zero-filled image equal to $b_0+b_1u/q_{90}(u)$ clipped to $[0,1]$, where $u$ is a guidance map and $q_{90}$ its 90th percentile in the scan. $b_0\in\{0,0.2,\ldots,1\}$ and $b_1\in\{0,0.5,1,2,4\}$ are chosen per acceleration and method on the other fold by heart SSIM. The fully sampled reference enters fusion in two places only: through the intensity scale shared by all images (see Reconstruction and preprocessing), and through tuning these two numbers on the training fold; it is also used to evaluate the result. The fusion results reported in the paper come from this implementation.

\paragraph{Statistics.} The resampling unit is the subject (imaging session). Values are averaged over frames, then over the scans of a subject, then over accelerations where stated; summaries are medians or means over subjects as captions state. Confidence intervals are percentile intervals from 2,000 subject bootstrap resamples. Paired comparisons use the Wilcoxon signed-rank test over subjects, and comparisons between field strengths the Kruskal--Wallis test. No correction for multiple comparisons is applied; intervals and $p$-values are descriptive.

\paragraph{Procedure.} For each fold $k\in\{1,2\}$: (i) fit the decoder, probe, controls and blending weights on the subjects of the other fold, choosing the probe penalty by leaving out one training subject at a time; (ii) apply them unchanged to the subjects of fold $k$; (iii) compute all metrics per frame, scan and acceleration. After both folds, aggregate per subject and summarize over all 26 subjects.